\documentclass[11pt]{article}

\usepackage[preprint]{acl}
\usepackage{times}
\usepackage{latexsym}
\usepackage{times}
\usepackage{latexsym}
\usepackage{array}
\usepackage{lipsum}
\usepackage{graphicx}
\usepackage{float}
\usepackage{subcaption}
\usepackage{geometry}
\usepackage{array}
\usepackage{booktabs}
\usepackage{CJKutf8}

\usepackage{breqn}
\usepackage{amsmath}
\usepackage{mathtools}
\usepackage[flushleft]{threeparttable}

\usepackage{rotating} 
\usepackage{booktabs} 
\usepackage{tabularx,siunitx}
\usepackage{makecell}
\usepackage{longtable}
\usepackage{comment}

\usepackage{caption}
\usepackage{amsmath,amssymb}
\usepackage{mathtools}
\usepackage{multirow}
\usepackage{multicol}
\usepackage{adjustbox}
\usepackage{pifont}
\usepackage{tabularx}
\usepackage{enumitem}
\usepackage{array, makecell}
\newcolumntype{P}[1]{>{\centering\arraybackslash}p{#1}}
\usepackage{siunitx}

\usepackage[T1]{fontenc}

\usepackage[utf8]{inputenc}

\usepackage{microtype}

\usepackage{inconsolata}

\usepackage{inconsolata}
\usepackage{xcolor,colortbl}
\usepackage{soul}

\definecolor{headcolor}{HTML}{018161}
\definecolor{relationcolor}{HTML}{d95f02}
\definecolor{tailcolor}{HTML}{6560a3}

\title{From Mind to Action: Reinforcement Fine-Tuning based E-commerce Customer Behavior Prediction with Theory of Mind}

\author{
Chunkit Chan$^{1,2}$\thanks{Work done during his internship at Amazon.com Inc.} \quad Yifan Gao$^{1}$ \quad Xin Liu$^{1}$ \quad Xiaoman Pan$^{1}$ \\
~\textbf{Jianshu Chen}$^{1}$ \quad \textbf{Weizhi Zhang}$^{1,3}$ \quad \textbf{Xinyang Zhang}$^{1}$ \quad ~\textbf{Binxuan Huang}$^{1}$ \\
~\textbf{Jingguo Liu}$^{1}$ \quad \textbf{Nasser Zalmout}$^{1}$ \quad \textbf{Xian Li}$^{1}$ \quad \textbf{Yangqiu Song}$^{1,2}$ \\
$^{1}$ Amazon Inc., Palo Alto, USA \\
$^{2}$ Hong Kong University of Science and Technology, Hong Kong SAR \\
$^{3}$ University of Illinois Chicago, USA\\
\texttt{ckchancc@cse.ust.hk, yifangao@amazon.com}
}

\begin{document}

\maketitle
\begin{abstract}
Theory of Mind (ToM), the ability to infer and attribute mental states of others, is a fundamental aspect of human cognition and decision-making.
In e-commerce environments, understanding customer mental states is essential for supporting diverse tasks including recommendation and sentiment analysis. However, existing approaches largely rely on task-specific architectures and shallow behavioral patterns, overlooking the structured mental-state reasoning that underlies customer decisions.
To address this gap, we introduce ECommerceToM, the comprehensive Theory-of-Mind benchmark for evaluating latent mental-state reasoning in e-commerce customer behavior understanding. ECommerceToM systematically annotates customer mental states using a Belief–Desire–Intention (BDI) framework and supports evaluation across six diverse tasks derived from the ECInstruct benchmark. Building on this benchmark, we further propose a BDI-enhanced reinforcement fine-tuning (RFT) framework that incorporates structured mental-state supervision to improve reasoning and transferability across e-commerce tasks in ECInstruct. Empirical results demonstrate that explicitly modeling customer mental states consistently improves performance over state-of-the-art baselines across diverse tasks in ECInstruct, particularly under in-domain and out-of-distribution settings involving unseen products and instructions within the e-commerce domain.
\end{abstract}

\section{Introduction}

\begin{figure}[t]
    \centering
    \includegraphics[width=0.5\textwidth]{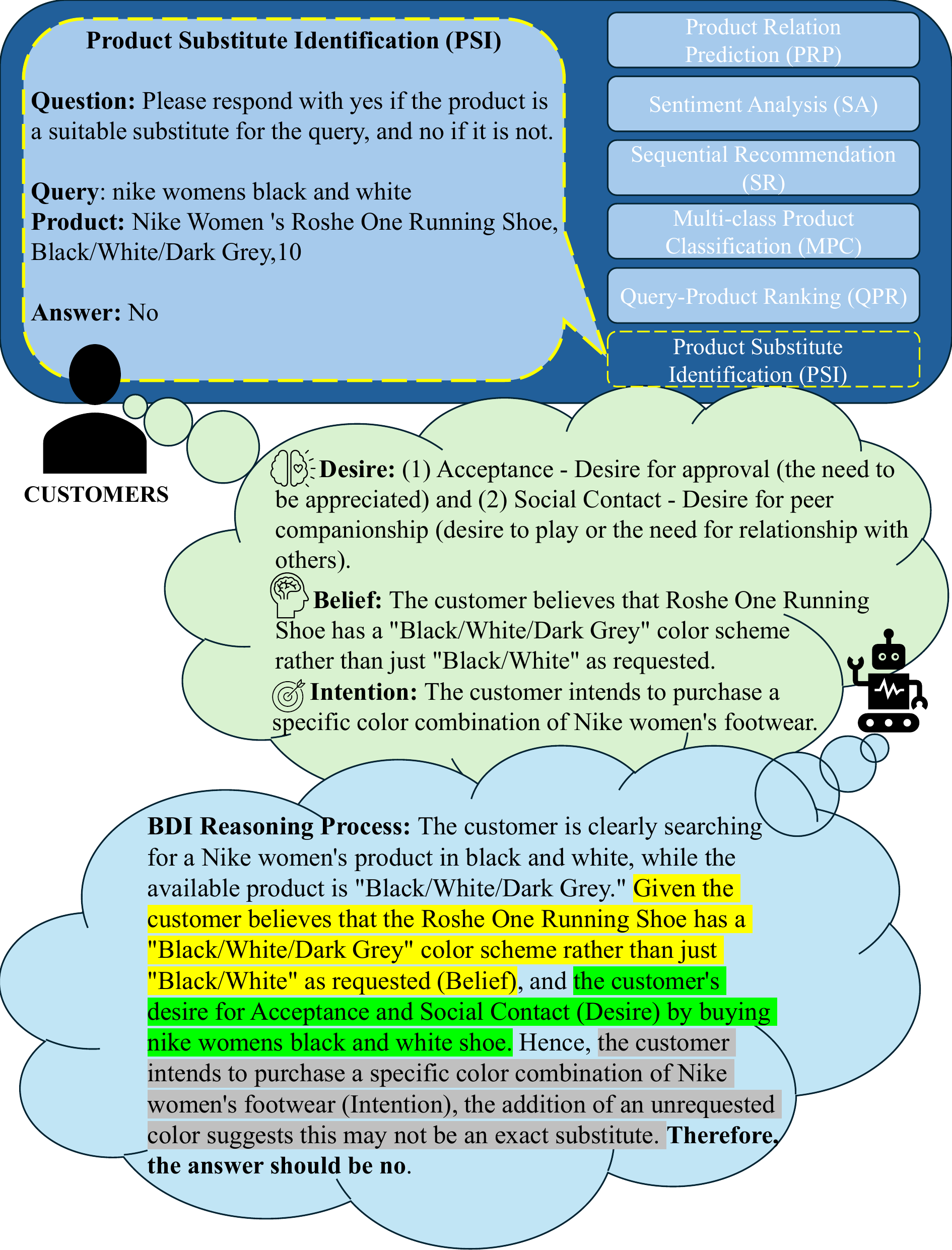}
    \vspace{-0.8 cm}
    \caption{A product substitute identification (PSI) task example with the annotated mental states (i.e., belief, desire, and intention) behind the customer and the corresponding BDI reasoning process in ECommerceToM.} 
    \label{fig:Example_ToM}
    \vspace{-0.7cm}
\end{figure}
Theory of Mind (ToM), the cognitive capacity to infer and attribute others' mental states, such as beliefs, desires, and intentions, is a cornerstone of human social cognition, enabling individuals to navigate complex interpersonal interactions~\citep{premack1978does, DBLP:conf/emnlp/MaSPC23}. ToM modeling underpins numerous applications, including multiagent-based simulation~\citep{DBLP:conf/ijcai/PynadathM05, DBLP:journals/corr/abs-2408-02559}, planning~\citep{DBLP:conf/ro-man/FavierSA23}, and various forms of reasoning and decision-making~\citep{DBLP:journals/ai/PereiraPS16, rusch2020theory}.
Large language models (LLMs) have achieved remarkable progress across a broad range of natural language processing (NLP) tasks~\citep{DBLP:journals/corr/abs-2303-12712}. Nevertheless, their ability to perform ToM reasoning, especially in real-world domains (e.g., e-commerce domain), remains underexplored. Prior studies have often been confined to controlled settings~\cite{BaronCohen1985DoesTA, DBLP:conf/emnlp/LeBN19}, leaving a critical question: \textit{can LLMs leverage ToM to understand and predict human behavior in complex, multi-task environments like e-commerce?}

In recent years, tremendous research efforts have been dedicated to developing effective e-commerce models. With reinforcement learning (RL) showing growing potential for enhancing reasoning ability of large language models~\citep{DBLP:journals/corr/abs-2501-12948, DBLP:journals/corr/abs-2501-12599}, especially in the reasoning-intensive or long-term planning tasks, there are some RL fine-tuning based models that have yielded promising results in specific e-commerce tasks~\citep{DBLP:journals/corr/abs-2501-18056, DBLP:journals/corr/abs-2408-16032, DBLP:journals/corr/abs-2503-24289}. However, a significant limitation persists: \textit{existing e-commerce models are typically task-specific and often exhibit limited transferability across diverse e-commerce scenarios}. This limitation becomes particularly problematic because modern e-commerce platforms constitute highly dynamic and interconnected ecosystems involving diverse customer behavior understanding tasks. 

To address these limitations, this work proposes a Belief–Desire–Intention (BDI) enhanced reinforcement fine-tuning framework that incorporates structured mental-state supervision into LLM reasoning. Specifically, our framework combines supervised fine-tuning with reinforcement optimization guided by BDI-aware reward modeling, encouraging the model to generate reasoning processes that are behaviorally consistent with customer mental states. Rather than treating customer behavior prediction as an isolated task-specific classification or ranking problem, our approach promotes transferable reasoning patterns shared across diverse e-commerce tasks.
As illustrated in Figure~\ref{fig:Example_ToM}, our framework explicitly models the customer’s latent mental states, including beliefs, desires, and intentions, to construct a structured BDI reasoning process for predicting downstream customer behaviors, such as whether a product satisfies the customer’s requirements or can serve as a suitable substitute. However, integrating Theory-of-Mind inspired reasoning into reinforcement fine-tuning presents a fundamental challenge: customer mental states are inherently latent and non-observable. Consequently, existing LLMs often struggle to generate structurally coherent and behaviorally plausible BDI reasoning processes, as evidenced by the experimental result shown in Table~\ref{tab:experiment}.

To facilitate structured mental-state reasoning in e-commerce environments, we introduce \textbf{ECommerceToM}, a benchmark built upon the Belief–Desire–Intention agent modeling theory~\citep{bratman1987intention}. ECommerceToM aims to support more transferable and robust customer behavior understanding across diverse e-commerce tasks. Traditional customer behavior prediction methods often rely primarily on surface-level behavioral patterns or task-specific supervision, while overlooking the latent mental states that drive customer decisions. In contrast, our framework explicitly models customers’ beliefs, desires, and intentions, enabling more accurate and interpretable customer behavior prediction across various tasks. 
Our contributions are summarized as follows:
{\begin{itemize}[leftmargin=*]
    \vspace{-0.2cm}
    \item We introduce ECommerceToM, a benchmark offering a multi-dimensional assessment of mental states (i.e., desires, beliefs, and intentions) to systematically evaluate how effectively LLMs can model customer psychology across diverse tasks of e-commerce.
    \vspace{-0.2cm}
    \item We propose a BDI-enhanced reinforcement fine-tuning framework that integrates structured mental-state supervision into LLM reasoning for customer behavior prediction.
    \vspace{-0.2cm}
    \item We conduct extensive experiments under in-domain and out-of-distribution settings, demonstrating that explicit mental-state reasoning improves cross-task transferability and robustness to unseen products and instructions within the e-commerce domain.
\end{itemize}}

\section{Related Works}
\subsection{Related Works for Theory of Mind}
Early computational efforts built upon foundational psychological experiments (i.e., the Sally-Anne test \cite{BaronCohen1985DoesTA}), including the ToM-bAbi dataset \cite{Grant2017HowCM} and its refinement into ToMi \cite{DBLP:conf/emnlp/LeBN19}, laid the groundwork for assessing false belief understanding as a core aspect of ToM. 
More recently, several new benchmarks have emerged to address limitations in previous ToM evaluations, offering more realistic and challenging scenarios.
FANToM \cite{DBLP:conf/emnlp/0002SZ0K0S23} assesses ToM capabilities in dialogue contexts, while TOMBench \cite{Chen2024ToMBenchBT} provides a comprehensive framework with 31 social cognition abilities across eight tasks. Furthermore, RecToM proposed a benchmark for evaluating ToM abilities in recommendation dialogues~\cite{li2025rectombenchmarkevaluatingmachine}.
Furthermore, NegotiationToM \cite{DBLP:conf/emnlp/ChanJYDF0L0WS24} explores multi-dimensional mental states (i.e., desire, belief, and intention) in real-world negotiation dialogues. 
While these advancements have significantly deepened our understanding of ToM in AI systems, exploring ToM capabilities in e-commerce environments remains underexplored, presenting a critical gap that our work aims to address. More related works on the theory of mind are provided in Appendix~\ref{sec:Related_Works_for_Theory_of_Mind}. 

\subsection{Reinforcement Learning for E-commerce}
Prior to the advent of large language models, reinforcement learning was extensively applied to e-commerce recommendation systems, framed as a Markov Decision Process (MDP) to optimize long-term user engagement through sequential decision-making \citep{wang2020kerl, zhao2018recommendations}; representative techniques included Deep Deterministic Policy Gradient (DDPG) \citep{liu2023exploration}, and Soft Q-Network (SQN) and Soft Actor-Critic (SAC) \citep{xin2020self}.
To address sparse reward signals, subsequent research has incorporated techniques such as negative sampling, contrastive learning, and sophisticated reward modeling \citep{ren2023contrastive,xin2022supervised,xin2022rethinking}. Building on this, the integration of RL with LLMs, notably through Reinforcement Learning from Human Feedback (RLHF)~\citep{DBLP:conf/nips/Ouyang0JAWMZASR22}, has been explored to align models with desirable properties like personalization and factuality. However, initial frameworks often relied on offline reward models, limiting adaptability and risking reward misspecification. While recent efforts have sought to incorporate direct recommender system signals, they remain constrained, either to offline preference optimization prone to overfitting or to narrow scenarios with fixed candidate sets \citep{sun2024rlrf4rec, lu2024aligning}. To address these limitations in transferability and dynamic adaptation, we propose a novel framework enhanced the transferability of LLMs across tasks by annotating BDI structures to guide reinforcement fine-tuning for LLMs in e-commerce tasks.

\section{ECommerceToM Benchmark}
\subsection{Dataset Composition}
ECommerceToM benchmark builds upon the public dataset ECInstruct~\citep{DBLP:conf/icml/0009LC0N24}, which encompasses six customer behavior-related tasks that span the e-commerce domain: \textit{Product Relation Prediction (PRP), Sentiment Analysis (SA), Sequential Recommendation (SR), Multi-class Product Classification (MPC), Product Substitute Identification (PSI), and Query-Product Ranking (QPR)}. Each task is designed to reflect a distinct aspect of e-commerce interaction. We sample 500 instances in each task and expand the annotation to include mental state labels (i.e., belief, desire, and intention) for each task instance. Therefore, ECommerceToM includes 3,000 instances annotated with belief, desire, and intention dimensions to explore the customers' mental states. Detailed task definitions and examples for all six tasks are provided in Appendix~\ref{sec:appendix_EToM}. 

\subsection{Theory of Mind in E-Commerce Tasks}
ECommerceToM, grounded in the Belief-Desire-Intention agent modeling method~\citep{bratman1987intention}, explicitly annotates the latent mental states (i.e., belief, desire, and intention) behind the customer based on given observable information. 
For a product substitute identification task example displayed in Figure~\ref{fig:Example_ToM}, the observable information includes the customer query and the product, while predicting whether the customer considers the product as a substitute and fulfills their requirements. Apart from Figure~\ref{fig:Example_ToM}, the prompt template and question sample for each dimension of ECommerceToM are shown in Figures~\ref{fig:belief_prompt}, \ref{fig:desire_prompt}, \ref{fig:intention_prompt}, \ref{fig:SA_belief_prompt}, \ref{fig:SA_desire_prompt}, and \ref{fig:SA_intention_prompt} in the Appendix.

\paragraph{Belief.} Belief refers to a mental state in which an individual assumes a specific stance, attitude, or opinion toward a proposition. In contemporary discussions within the field of philosophy of mind, the term “belief” is commonly employed to denote an individual’s cognitive stance or acceptance of something as true or holding it to be the case~\citep{turiel2008development}. Note that this notion of belief does not inherently require active reflection, nor does it necessitate truthfulness~\citep{armstrong1973belief, moses1993young}. 

\paragraph{Desire.} Desires are motivational states that do not necessarily imply commitment, though they usually affect actions~\citep{malle2001distinction,kavanagh2005imaginary}. Unlike beliefs, desires are neither right nor wrong; they are fulfilled or unfulfilled~\citep{searle1983intentionality}. In ECommerceToM, building upon Reiss's 16 basic desire theory~\cite{reiss2004multifaceted}, we formulate the options of multi-choice question in the desire task as the 16 basic desire and their corresponding definition. These desires include physical exercise, eating, order, saving, tranquility, romance, family, acceptance, social contact, independence, vengeance, honor, power, status, curiosity, and idealism. More detailed definitions of these desires are in Table~\ref{tab:reiss_definitions} in the Appendix. 

\paragraph{Intention.} Intention is a mental state formed through rational planning toward a goal based on the desires and beliefs of the agent. Intentions have been extensively explored in psychological tests, such as action prediction~\citep{malle2001distinction} and intention attribution to abstract figures~\citep{castelli2006valley}.

\subsection{Annotation \& Statistics}
Our dataset builds upon the ECInstruct benchmark, which we extend with comprehensive ToM annotations. To minimize the subjectivity of annotators and ensure the high quality and logical consistency of the cognitive reasoning chains, we developed a rigorous four-stage annotation pipeline:

\paragraph{\textbf{Stage 1 Mental States Generation From LLM.}} 
To constrain the search space and reduce bias, annotators were not given an open-ended slate. Instead, they identified relevant mental states from a curated set of options. Therefore, we employ the Claude 3.7 model~\cite{Claude37sonnet} to generate the plausible mental states for the belief and intentions dimensions. Each dimension will have at least 4 options distilled from the LLM. For the desire dimension, options were grounded in Reiss’s 16 Basic Human Desires (e.g., Order, Social Contact, Acceptance), providing a psychologically validated taxonomy for multi-choice selection. To mitigate potential bias introduced by LLM-generated mental states, these outputs were treated as non-exhaustive suggestions subject to human verification and revision. Further details on the rationale for LLM-assisted candidate generation and the adopted safeguards are provided in Appendix~\ref{Bias_Mitigation}.

\paragraph{\textbf{Stage 2 Mental State Identification.}} 
Three annotators who were graduate students in English-speaking universities were recruited to conduct the annotation. To ensure high-quality annotations, each annotator underwent a preliminary training phase to understand the definitions and examples associated with each task. Then, we evaluated performance on an initial pilot of 100 instances, followed by a collaborative review session to resolve typical errors.
Moreover, we provide guidelines to strictly enforce inference derived from observable information, such as customer queries and product attributes, preventing speculative assumptions about user behavior. Three human annotators identify relevant and plausible beliefs, desires, and intentions for driving customers' actions for each instance in each task, following established frameworks for mental state categorization.
The annotation instruction and annotation template are presented in Figures~\ref{fig:Annotation_BackGround_1}, ~\ref{fig:Annotation_BackGround_2}, ~\ref{fig:Annotation_BackGround_3}, ~\ref{fig:Annotation_BackGround_4}, ~\ref{fig:Annotation_BackGround_5},~\ref{fig:Annotation_BackGround_6},~\ref{fig:Annotation_BackGround_7},~\ref{fig:Annotation_BackGround_8},~\ref{fig:Annotation_BackGround_9}, and \ref{fig:Annotation_BackGround_10} in the Appendix. The detailed statistics and comparison with contemporary ToM datasets are shown in Table~\ref{tab:kappa} in the Appendix.

\paragraph{\textbf{Stage 3. BDI Reasoning Process Formation.}} After completing the annotation of these BDI dimensions, we feed the annotated mental states to the Claude 3.7 model and require the LLM to establish causal relationships between mental states for forming the BDI reasoning process. This was followed by an iterative human-in-the-loop refinement, where annotators identify if the BDI chains logically and sufficiently explain the observed behavior. 
The low-quality BDI reasoning process will be iteratively refined by human annotators, and the annotation will be repeated until it achieves a high inter-annotator agreement score.

\paragraph{\textbf{Stage 4 Human Annotation and Agreement.}} 
The final dataset comprises 3,000 annotated examples across the six tasks, with each example containing ground-truth mental state labels and BDI reasoning process. 
The final belief, desire, intention labels and reasoning chains were independently reviewed by three human annotators, who could freely accept, modify, reject, or rewrite the suggested candidates according to the annotation guidelines. Disagreements were resolved through discussion until consensus was reached. Although annotating ECommerceToM requires understanding complex e-commerce scenario, we observed high inter-annotator agreement. The average Fleiss’s $\kappa$ is 80.03\% \cite{fleiss1971measuring} for each BDI dimension of ECommerceToM benchmark, while The Fleiss Kappa for BDI reasoning process is 80.87\%. The breakdown computation of $\kappa$ is shown in Table~\ref{tab:kappa} in the Appendix. More details of the mitigation of bias and potential risks during annotation process are in Appendix~\ref{Bias_Mitigation} and \ref{Mitigate_Potential_Risk}.

\section{Reinforcement Fine-Tuning with Theory of Mind}
We propose a framework that treats Theory of Mind as a core reasoning capability internalized during training. Our approach transitions from initialization to supervised internalization, and finally to reinforcement optimization.

\subsection{Initialization and Supervised Internalization}
A fundamental challenge in applying Theory of Mind to e-commerce is that mental states are latent and non-observable. Therefore, most LLMs receive poor performance on the ECommerceToM benchmark (as demonstrated in Table~\ref{tab:experiment}) and may not generate a structurally plausible BDI reasoning chain. In such cases, we first conduct supervised fine-tuning (SFT) on 3,000 instances enriched with our BDI reasoning chains. This stage is critical for the model to internalize the latent causal links between customer mental states and their eventual behavior, providing a stable foundation for reinforcement learning.

\subsection{Rule-Based Reward Modeling}
\paragraph{(1) Format Reward:} We enforce a specific response structure using regular expression-based validation. Specifically, the model must wrap its reasoning in \verb|<think></think>| tags and provide the final answer within \verb|<answer></answer>| tags. The format reward function is defined as follows:
\scalebox{0.8}{\parbox{1.10\linewidth}{
\begin{align}
    r_{\text{format}} = \begin{cases}
1, & \text{if the response follows the required format.} \\
-1, & \text{otherwise.}
\end{cases}
\end{align}
}}
\vspace{-0.6cm}
\paragraph{(2) Answer Reward:} Once the response passes the format check, we evaluate whether the model’s response successfully matches the target (i.e., ground truth). The answer reward function is defined as follows:

\scalebox{0.8}{\parbox{1.10\linewidth}{
\begin{align}
r_{\text{answer}} = \begin{cases}
2, & \text{if the correct answer appears in response.} \\
-1.5, & \text{if it does not appear correct answer.} \\
-2, & \text{if the response returns no valid results.}
\end{cases}
\end{align}
}}
\vspace{-0.6cm}
\paragraph{(3) BDI Reward:} To enforce the model to generate a plausible BDI reasoning process, we verify the generated reasoning process during the GRPO training by using the LLM-as-a-Judge method~\cite{DBLP:journals/corr/abs-2411-15594} to determine whether the generated reasoning process follows the BDI principle as provided to the annotator and can reach the final customer behavior. The LLM-as-a-Judge prompt template is in Figure~\ref{tab:bdi_llm_judge_prompt} and the detailed reliability analysis of LLM-as-a-Judge is provided in Appendix~\ref{sec:LLM-as-a-Judge}. The reward function is defined as follows:

\scalebox{0.75}{\parbox{1.10\linewidth}{
\begin{align}
    r_{\text{BDI}} &= \begin{cases}
    1, & \text{if the response follows BDI principle and reach} \\ 
     & \text{to customer behavior.}\\
    0.5, & \text{if the response only follows BDI principle.} \\ 
    -1, & \text{otherwise}\\
\end{cases}
\end{align}
}}
\vspace{-0.5cm}
\subsection{BDI-Based Group Relative Policy Optimization}

\paragraph{Group Relative Policy Optimization} 
To explore the transferability of the BDI reasoning process of LLMs on unseen instances, we employ Group Relative Policy Optimization~(GRPO) \citep{grpo}, a memory-efficient reinforcement learning algorithm well-suited for LLM-based frameworks. GRPO eliminates the need for a separate, large critic model by calculating a relative reward baseline from a group of sampled outputs. Specifically, for each question $q$, GRPO samples a group of outputs $\{o_1, o_2, \cdots, o_G\}$ from the old policy $\pi_{\theta_{old}}$ and then optimizes the policy model $\pi_{\theta}$ by maximizing the following objective:

\begin{equation}
\resizebox{0.98\hsize}{!}{$\displaystyle  
\begin{aligned}
\mathcal{J}_{\text{GRPO}}(\theta) = 
&\mathbb{E}_{\substack{q \sim P(Q), \\ \{o_i\}_{i=1}^G \sim \pi_{\theta_{\text{old}}}(O|q)}}
\frac{1}{G}\sum_{i=1}^G \Bigg[ 
\min\!\bigg( \frac{\pi_\theta(o_i |q)}{\pi_{\theta_{\text{old}}}(o_i |q)} A_i, \\
&\text{clip}\!\Big( \frac{\pi_\theta(o_i |q)}{\pi_{\theta_{\text{old}}}(o_i |q)}, 
1 - \epsilon, 1 + \epsilon \Big) A_i \bigg) 
- \beta \mathbb{D}_{\text{KL}}\big(\pi_{\theta} \| \pi_{\text{ref}}\big) \Bigg].
\end{aligned}$}  
\end{equation}
\\
where $\epsilon$ and $\beta$ are default hyper-parameters, and $A_i$ is the advantage, computed using a group of rewards $\{r_1, r_2, \ldots, r_G\}$ corresponding to the outputs within each group:
\begin{equation}
    A_i = \frac{r_i - {\mathrm mean(\{r_1, r_2, \cdots, r_G\})}}{{\mathrm std(\{r_1, r_2, \cdots, r_G\})}}.
\end{equation}
\\
Moreover, the GRPO implementation directly incorporates the KL-divergence into the loss function, instead of including the KL-divergence as part of the reward function. This approach simplifies the computation and avoids unnecessary complexity. Therefore, GRPO employs an unbiased estimator for the KL-divergence, formulated as:

\begin{equation}
    \mathbb{D}_{KL}\left(\pi_{\theta} || \pi_{ref}\right) = \frac{\pi_{ref}(o_i|q)}{\pi_{\theta}(o_i|q)}- \log\frac{\pi_{ref}(o_i|q)}{\pi_{\theta}(o_i|q)} - 1,
\end{equation}

\begin{table*}[!t]
\small
\centering
\setlength\tabcolsep{4pt}
\scalebox{0.72}{
\begin{tabular}{l|c|c|c|c|c|c}
\toprule
\multicolumn{1}{c|}{\multirow{2}{*}{\textbf{Model}}} & \multicolumn{2}{c|}{\textbf{Belief}} & \multicolumn{2}{c|}{\textbf{Desire}} & \multicolumn{2}{c}{\textbf{Intention}}\\

                          & Exact.Match.(\%)    & Macro.F1(\%)      & Exact.Match.(\%)    & Macro.F1(\%)  & Exact.Match.(\%)    & Macro.F1(\%) \\
\midrule
Random	 & 5.59	 & 24.09	 & 1.62	 & 17.11	 & 3.20	 & 22.12\\
Majority 	 & 6.70	 & 28.90	 & 1.94	 & 20.53	 & 3.84	 & 26.54\\
Mistral-Medium-3-Instruct	                & 10.80 & 54.18 & 3.03	& 36.23	& 6.17	& 46.27\\
Mistral-Medium-3-Instruct (CoT)	            & 13.03	& 58.18	& 4.10	& 36.23	& 8.17	& 46.29\\
Llama-4-Maverick-17B-128E-Instruct	        & 12.77	& 59.18	& 4.60	& 35.23	& 8.10	& 47.30\\
Llama-4-Maverick-17B-128E-Instruct (CoT) 	& 13.53	& 61.18	& 4.90	& 36.23	& 8.50	& 48.28\\
Gemma-3-27b-it	                            & 10.87	& 60.17	& 0.63	& 34.24	& 6.13	& 47.30\\
Gemma-3-27b-it (CoT)	                    & 10.93	& 61.18	& 0.90	& 35.24	& 6.23	& 47.31\\
\midrule
Qwen3-235B-A22B        	 & 10.53	& 55.00	& 4.53	& 37.00	& 4.03	& 47.00\\
Qwen3-235B-A22B (CoT)	 & 10.87	& 59.00	& 4.80	& 37.00	& 6.67	& 47.00\\
GPT-OSS-120B	         & 12.27	& 57.19	& 7.63	& 37.23	& 7.37	& 45.29\\
GPT-OSS-120B (CoT) 	     & 12.90	& 58.39	& 7.13	& 37.24	& 7.47	& 47.29\\
O4-mini	                 & 13.49	& 62.90	& 7.85	& 40.95	& 9.10	& 49.82\\
O4-mini (CoT)	         & 14.19	& 64.00	& 8.40	& 40.96	& 9.21	& 51.00\\
Gemma-4-31B	        &11.09	&65.27	&8.51	&33.84	&7.56	&48.63\\
Gemma-4-31B (CoT)	&11.40	&\underline{67.13}	&8.75	&34.81	&7.78	&50.01\\
GPT-5.5	        &\underline{15.51}	&66.05	&\underline{9.03}	&\underline{44.23}	&\underline{10.47}	&\underline{52.31}\\
GPT-5.5 (CoT)	&\textbf{15.98}	&\textbf{68.03}	&\textbf{9.30}	&\textbf{45.55}	&\textbf{10.78}	&\textbf{53.88}\\

\midrule
Human                & 45.12		& 84.82		& 30.02		& 60.26		& 45.55		& 80.18\\
\midrule
\end{tabular}
}
\vspace{-0.4cm}
\caption[Main results on ECommerceToM.]{
Main results of models for the ECommerceToM. The best results are \textbf{bold-faced}, and the second-best ones are \underline{underlined}. The details of human evaluation are shown in Appendix~\ref{sec:Appendix_for_huamn_performance}.
}
\vspace{-0.7cm}
\label{tab:experiment}
\end{table*}

\section{Experimental Setting}
\subsection{Experimental Setup in ECommerceToM} 
In this work, we test 8 recent state-of-the-art large language models, such as O4-mini~\cite{openai2025o4card}, Gemma-4-31B~\cite{DBLP:journals/corr/abs-2607-02770}, and GPT-5.5~\cite{DBLP:journals/corr/abs-2601-03267}. 
By following the common practices in the theory of mind field~\citep{DBLP:conf/emnlp/0002SZ0K0S23,DBLP:journals/corr/abs-2306-15448}, we test these models with two types of prompts: (1) zero-shot prompting, and we utilize the prompt template in the original paper. (2) Another one is the chain-of-thought (CoT) prompting method by following~\citet{DBLP:conf/nips/Wei0SBIXCLZ22}.
We report the exact match accuracy, micro F1 score, and macro F1 score for the multi-label desire, belief, and intention classification by following~\citet{DBLP:conf/aaai/HouLWCL21, DBLP:conf/acl/MogheRGVKB23}. More details of the models are reported in Appendix~\ref{sec:Baseline_models_ECommerceToM}.

\subsection{Experimental Setup for Reinforcement Fine-Tuning}
\paragraph{Evaluation Dataset For Reinforcement Fine-Tuning}
The RFT models will be evaluated on the public dataset ECInstruct~\citep{DBLP:conf/icml/0009LC0N24}. Our RFT model will validate the task performance on ECInstruct, which covers both in-domain and out-of-domain evaluation settings. The training dataset for Supervised Fine-Tuning includes 3,000 instances with annotated BDI reasoning processes, and GRPO training on 60,000 instances (i.e., each task has 10,000 instances). The testing set is 1,000 instances for each evaluation task in both IND and OOD settings. All experiments are conducted with 8 $\times$ NVIDIA A100 (80\text{GB}). The detailed hyperparameters are shown in the appendix~\ref{sec:hyparameter_grpo}. 

\subsection{Baseline Models in ECInstruct}
In ECInstruct, we evaluate our model against a comprehensive set of baselines to ensure a rigorous comparison. Following the evaluation framework of the ECInstruct benchmark~\citep{DBLP:conf/icml/0009LC0N24}, we adopt model performance as reported in the original ECInstruct benchmark study~\citep{DBLP:conf/icml/0009LC0N24}. 
This includes: \textbf{(1)} eCeLLM series models proposed by the original work (e.g., eCeLLM-L).
\textbf{(2)} general-purpose LLMs such as GPT-4 Turbo~\citep{DBLP:journals/corr/abs-2303-08774}; and 
\textbf{(3)} \mbox{e-commerce} LLMs which are EcomGPT~\citep{DBLP:conf/aaai/LiMWHJ0X0J24}; and \textbf{(4)} SoTA task-specific models such as \mbox{gSASRec}~\citep{DBLP:conf/ijcai/PetrovM24}. 
To ensure an up-to-date and fair comparison, we implement and evaluate an additional set of models. This includes: (1) Supervised fine-tuning and proximal policy optimization (PPO)~\cite{DBLP:journals/corr/SchulmanWDRK17} on 90,222 training instances; and (2) Recent state-of-the-art reasoning models (e.g., O4-mini~\cite{openai2025o4card}). All details of baseline models are reported in the Appendix~\ref{sec:Baseline_models}.

\begin{table*}[!t]
  \centering
  \footnotesize
  \scalebox{0.85}{
      \begin{tabular}{
        @{\hspace{6pt}}l@{\hspace{3pt}}  
 	@{\hspace{5pt}}c@{\hspace{6pt}} 
	@{\hspace{4pt}}c@{\hspace{6pt}} 
	@{\hspace{4pt}}c@{\hspace{4pt}} 
	@{\hspace{3pt}}c@{\hspace{7pt}} 
        @{\hspace{0pt}}c@{\hspace{6pt}}  
        @{\hspace{4pt}}c@{\hspace{7pt}}  
        @{\hspace{8pt}}c@{\hspace{7pt}}  
      }
      \toprule
      \multirow{2.5}{*}{Model} 
       & PRP & SA & SR & MPC & PSI & QPR \\
      \cmidrule(lr){2-7}
       & Macro F1 & Macro F1 & HR@1 & Accuracy & F1 & NDCG & \\
      \midrule
      GPT-4 Turbo  & 32.6 & 51.6 & 38.7 & 61.1 & 19.5 & \underline{87.5} \\
      Gemini Pro  & 13.6  & 47.0 & 26.9 & 58.4 & 24.8 & 82.1  \\ 
      Claude 2.1  & 27.5  & 41.5 & 6.6 & 65.5 & 27.3 & 82.1  \\ 
      Llama-2 13B-chat  & 33.3  & 18.8 & 5.6 & 50.4 & 25.2 & 81.5 \\ 
      Mistral-7B Instruct-v0.2 & 32.4 & 47.0 & 16.4 & 52.9 & 30.5 & 84.2 \\
      DeepSeek R1           & 35.9    & 52.6  & 32.5  & 64.8  & 27.5 & 83.4\\
      Qwen3-235B-A22B       & 37.5	& 53.0	& 34.5	& 65.0	& 25.4	& 82.7\\
      O4-mini	              & 38.5	& 54.8	& 41.6	& 63.1	& 23.0	& 85.0\\
      \midrule
      EcomGPT  & 9.1 & 18.8 & 4.2 & 54.0 & 17.0 & 0.0 \\
      SoTA task-specific model & 58.8 & 57.3 & 26.5 & 70.3 & \underline{38.9} & 85.9 \\     
      eCeLLM-S \scriptsize{\textit{3B}} & 51.8  & 59.6 & 47.9 & 65.0 & 39.2 & 87.0\\
      eCeLLM-M \scriptsize{\textit{7B}} & 55.8  & 63.9 & \underline{54.2} & 69.6 & 30.5 & \underline{87.6} \\
      eCeLLM-L \scriptsize{\textit{13B}} & 61.1 & \underline{64.8} & 52.6 & 68.4 & 50.1 & 87.0 \\
	\midrule
      Qwen3-8B  & 21.4 & 44.0 & 21.5	& 56.2 & 27.9	& 41.8 \\
      Qwen3-8B (SFT) & 59.8	& 58.8	& 41.3	& 67.9	& 39.8	& 86.4 \\
      Qwen3-8B (PPO) & 37.2 & 44.0 & 20.5 & 58.3 & 37.8 & 81.2 \\
      Qwen3-8B (GRPO) & 49.3	& 49.2	& 25.3	& 65.3	& 43.0	& 84.6 \\
      Qwen3-8B (SFT+PPO)      & 45.2 &	60.8	& 45.5 &	70.1 &	43.4 &	82.6 \\
      Qwen3-8B (SFT+GRPO)      & \underline{61.7} &	64.3 &	47.0 &	\underline{71.0} &	\underline{51.9} &	87.3 \\ 
      \midrule    
      Qwen3-8B (GRPO+BDI) & 51.8  & 51.9 & 30.2 & 67.6 & 45.5 & 86.6 \\
      Qwen3-8B (SFT+GRPO+BDI) & \textbf{62.8} &	\textbf{65.8} &	\textbf{54.5} &	\textbf{71.5} &	\textbf{53.4} &	\textbf{87.9} \\
      \bottomrule
      \end{tabular}}
      \vspace{-0.3cm}
      \caption[Overall performance in IND evaluation.]{Overall Performance (\%) in IND Evaluation. eCeLLM-L, eCeLLM-M, and eCeLLM-S SFT on 10 tasks from ECInstruct include 90,222 training instances.  
      SoTA task-specific models are shown in Table~\ref{tbl:baseline} in Appendix~\ref{sec:Baseline_models}. A case study of the reasoning process is displayed in Table~\ref{tab:case_study} in the Appendix.}
      \label{tab:overall_indomain}
      \vspace{-0.6cm}
\end{table*}

\section{Experimental Result}
\subsection{Main Result on ECommerceToM}
As shown in Table~\ref{tab:experiment}, we evaluate LLMs on the ECommerceToM benchmark across three ToM dimensions: belief understanding, desire recognition, and intention prediction. 
The results reveal that commercial Theory of Mind reasoning remains highly challenging for current LLMs, and all models performed worse than humans, with peak performances reaching only 15.98\% accuracy and 68.03\% F1 score for belief understanding, 9.30\% accuracy and 45.55\% F1 score for desire recognition, and 10.78\% accuracy and 53.88\% F1 score for intention prediction. 
The relatively low absolute scores across all models and dimensions highlight fundamental limitations in current LLMs' ability to understand complex commercial motivations and consumer behavior patterns. It may because of reporting bias~\cite{DBLP:conf/cikm/GordonD13} inherent in LLMs' pre-training corpora resulting from the mental states are latent and less representative in the pre-training corpora. This finding highlights the value of ECommerceToM and indicates that advancing commercial Theory of Mind capabilities will likely require specialized training approaches that can better model the complex interplay between social cognition and economic behavior.

\subsection{Experimental Results on ECInstruct}
In Tables~\ref{tab:overall_indomain} and~\ref{tab:overall_outdomain}, our proposed model consistently outperforms all baselines across the six e-commerce tasks in both IND and OOD settings. Qwen3-8B with the proposed BDI framework (SFT+GRPO+BDI) shows superior performance, indicating that incorporating a cognitive reasoning process into LLMs significantly enhances transferability in various e-commerce tasks. Compared to state-of-the-art generalist models like DeepSeek R1 and Qwen3-235B, our approach achieves a significant margin in tasks requiring deep preference understanding, such as Product Relation Prediction (PRP) and Sentiment Analysis (SA). Moreover, when training GRPO or PPO directly from Qwen3-8B without prior supervised fine-tuning, it underperforms the SFT model. This highlights the contribution of the training data in the SFT model for helping LLMs become familiar with the task. Furthermore, a clear performance gain where reinforcement learning techniques substantially enhance SFT model capabilities beyond supervised fine-tuning alone.

\begin{table}[!t]
  \centering
  \footnotesize
  \scalebox{0.85}{
      \begin{tabular}{
        @{\hspace{6pt}}l@{\hspace{3pt}}  
 	@{\hspace{5pt}}c@{\hspace{6pt}} 
	@{\hspace{4pt}}c@{\hspace{4pt}} 
	@{\hspace{3pt}}c@{\hspace{7pt}} 
      }
      \toprule
      \multirow{2.5}{*}{Model} 
       & PRP & SA & SR  \\
       & Macro F1 & Macro F1 & HR@1  \\
      \midrule
      GPT-4 Turbo  & 39.2 & 51.0 & 19.8 \\
      Gemini Pro & 12.3 & 45.4 & 11.6 \\ 
      Claude 2.1 & 27.7 & 36.9 & 3.6 \\
      Llama-2 13B-chat & 32.4 & 17.8 & 5.0 \\
      Mistral-7B Instruct-v0.2 & 32.7 & 43.8 & 10.8\\      
      EcomGPT  & 9.6 & 17.8 & 2.3 \\
      DeepSeek R1           & 39.3    & 53.4  & 20.8  \\
      Qwen3-235B-A22B       & 37.5	& 52.6	& 19.5	\\
      O4-mini	              & 41.2	& 54.4	& 21.6	\\
      SoTA task-specific model &  50.7 & 56.7 & 8.1\\
	\midrule
      eCeLLM-S \scriptsize{\textit{3B}} & \underline{55.8} & 62.9 & 27.3  \\
      eCeLLM-M \scriptsize{\textit{7B}} & 50.2 & 64.0 & \underline{28.0}  \\
      eCeLLM-L \scriptsize{\textit{13B}} & 52.0 & 56.5 & 24.1\\
      
	\midrule
      Qwen3-8B              & 27.9 & 45.3 & 12.3 \\
      Qwen3-8B (SFT)        & 51.8 & 62.6	& 20.9 \\
      Qwen3-8B (PPO)        & 31.7 & 50.8 & 13.9 \\
      Qwen3-8B (GRPO)       & 43.8 & 56.0	& 14.8 \\
      Qwen3-8B (GRPO+BDI)   & 46.3 & 58.7 & 16.7\\
	\midrule      
      Qwen3-8B (SFT+PPO)      & 39.7              &	63.6	& 20.9\\
      Qwen3-8B (SFT+GRPO)     & 54.12 &	\underline{64.1}    & 24.4  \\ 
      Qwen3-8B (SFT+GRPO+BDI) & \textbf{57.21}    &	\textbf{66.5} &	\textbf{29.9}  \\
      \bottomrule
      \end{tabular}}
      \vspace{-0.3cm}
      \caption[Overall performance in OOD evaluation.]{Overall Performance (\%) in OOD Evaluation. eCeLLM-L, eCeLLM-M, and eCeLLM-S SFT on 10 tasks from ECInstruct include 90,222 training instances.  SoTA task-specific model refer to Table~\ref{tbl:baseline} in Appendix~\ref{sec:Baseline_models}.}
      \label{tab:overall_outdomain}
      \vspace{-0.6cm}
\end{table}

\begin{table*}[!t]
\small
\centering
\vspace{-1cm}
\scalebox{0.82}{
\begin{tabular}{l|c|c|c|c|c|c}
\toprule
\multirow{2.5}{*}{Model} 
& PRP & SA & SR & MPC & PSI & QPR \\
\cmidrule(lr){2-7}
& Macro F1 & Macro F1 & HR@1 & Accuracy & F1 & NDCG \\
\midrule
Task-specific (GRPO)            & 49.8\tiny{$\pm$1.39} & 50.2\tiny{$\pm$1.06} & 26.5\tiny{$\pm$1.18} & 64.0\tiny{$\pm$2.56} & 40.2\tiny{$\pm$2.05} & 77.2\tiny{$\pm$2.52} \\
Task-specific (SFT+GRPO)        & 59.8\tiny{$\pm$1.14} & 61.9\tiny{$\pm$0.86} & 47.1\tiny{$\pm$0.96} & 70.3\tiny{$\pm$2.09} & 42.2\tiny{$\pm$1.68} & 87.2\tiny{$\pm$2.06} \\ 
Task-specific (SFT+GRPO+BDI)    & 60.4\tiny{$\pm$1.11} & 62.5\tiny{$\pm$0.84} & 47.6\tiny{$\pm$0.94} & 71.0\tiny{$\pm$2.04} & 42.6\tiny{$\pm$1.64} & 88.1\tiny{$\pm$2.02} \\
\midrule
Multi-task (GRPO)               & 48.3\tiny{$\pm$1.38} & 48.2\tiny{$\pm$1.05} & 24.8\tiny{$\pm$1.16} & 64.0\tiny{$\pm$2.53} & 42.1\tiny{$\pm$2.03} & 82.9\tiny{$\pm$2.49} \\
Multi-task (SFT+GRPO)           & 60.5\tiny{$\pm$1.13} & 63.0\tiny{$\pm$0.85} & 46.1\tiny{$\pm$0.95}	& 69.6\tiny{$\pm$2.07}	& 50.9\tiny{$\pm$1.66}	& 85.6\tiny{$\pm$2.04} \\
Multi-task (SFT+GRPO+BDI)       & 61.5\tiny{$\pm$1.10}	& 64.5\tiny{$\pm$0.84}	& 53.4\tiny{$\pm$0.93}	&71.8\tiny{$\pm$2.02}	&52.3\tiny{$\pm$1.63}	&88.5\tiny{$\pm$2.00}\\
\bottomrule
\end{tabular}}
\vspace{-0.3cm}
\caption{Performance Comparison of Task-specific RFT versus Multi-Task RFT with Qwen3-8B model in IND Evaluation. The mean and standard deviation of three runs are reported.}
\vspace{-0.2cm}
\label{tab:task-specific_model_performance}
\end{table*}

\begin{table*}[!t]
\small
\vspace{-0.2cm}
\centering
\scalebox{0.88}{
\begin{tabular}{l|c|c|c|c|c|c}
\toprule
\multirow{2.5}{*}{Model} 
& PRP & SA & SR & MPC & PSI & QPR \\
\cmidrule(lr){2-7}
& Macro F1 & Macro F1 & HR@1 & Accuracy & F1 & NDCG \\
\midrule
GRPO & 49.3 & 49.2	& 25.3	& 65.3	& 43.0	& 84.6 \\
GRPO+Neutral CoT & 49.8 & 49.4 & 25.6 & 64.6 & 43.9 & 83.8 \\
GRPO+NLC-Neutral CoT	& 50.3	& 48.4	& 25.9	& 65.2	& 41.3	& 81.3\\
GRPO+BDI & 51.8  & 51.9 & 30.2 & 67.6 & 45.5 & 86.6 \\
\midrule
SFT & 59.8	& 58.8	& 41.3	& 67.9	& 39.8	& 86.4 \\
SFT+N.CoT & 58.5	& 59.2	& 41.5	& 66.4	& 40.0	& 84.2 \\
SFT+NLC-Neutral CoT	& 56.7	& 59.8	& 40.7	& 67.1	& 40.4	& 79.1\\
SFT+BDI  & 60.2	& 60.4	& 42.4	& 68.5	& 40.8	& 87.5 \\
\midrule
SFT+GRPO & 61.7 &	64.3 &	47.0 &	71.0 & 51.9 &	87.3 \\
SFT+GRPO+Neutral CoT&	62.0&	64.6&	47.2	&70.6	&51.9&	85.6\\
SFT+GRPO+NLC-Neutral CoT	& 58.3	& 62.7	& 47.7	& 69.2	& 52.4	& 86.5\\
SFT+GRPO+BDI & 62.8 &	65.8 & 54.5 &	71.5 &	53.4 &	87.9 \\
\midrule
\midrule
SFT w GRPO+BDI & 59.9 &	62.4 &	45.6 &	68.8 & 50.3 &	84.6 \\
SFT+BDI w GRPO  & 62.8 &	65.8 & 54.5 &	71.5 &	53.4 &	87.9 \\
\bottomrule
\end{tabular}
}
\vspace{-0.3cm}
\caption{Performance Comparison on BDI reasoning chain infusion methods with Qwen3-8B model in IND Evaluation. Ablation of when the BDI chain is integrated: 
(1) \textit{GRPO+BDI}: BDI reasoning chain used to compute rewards during GRPO.
(2) \textit{SFT+BDI}: BDI reasoning chain concatenated with the answer during Supervised Fine-Tuning.
(3) \textit{SFT w GRPO+BDI}: Standard SFT, then GRPO with BDI-based rewards. 
(4) \textit{SFT+BDI w GRPO}: SFT with BDI reasoning chain, followed by standard GRPO. 
\textit{Neutral CoT} indicates the Neutral Chain-of-Thought reasoning chain distilled from the Claude 3.7 model with similar reasoning length as the BDI reasoning chain.
\textit{NLC-Neutral CoT} denotes Non-Length-Constrained Neutral CoT generated without length restrictions.
}

\label{tab:Ablation_model_performance}
\vspace{-0.6cm}
\end{table*}

\subsection{Task-Specific RFT vs Multi-Task RFT}
Our experimental results provide strong empirical validation that e-commerce models benefit from the integration of ToM reasoning ability. 
To ensure a fair comparison, all models in Table~\ref{tab:task-specific_model_performance} are trained with the exact same model size, data amount, and compute budget (see Appendix~\ref{sec:appendix_result_Multi-Task} for details).
As shown in Table~\ref{tab:task-specific_model_performance}, integrating explicit BDI modeling consistently improves performance across all tasks in ECInstruct. The most compelling evidence emerges in the multi-task setting, where our Multi-task (SFT+GRPO+BDI) framework achieves the highest scores on all tasks. Notably, it demonstrates superior cross-task generalization, with a dramatic gain on Session Recommendation, achieving an HR@1 of 53.4\% compared to 26.5\% for the task-specific baseline. This shows that a shared BDI representation enables the model to effectively transfer knowledge about user mental states across diverse contexts. These results confirm that moving beyond task-specific patterns to explicitly model user beliefs, desires, and intentions is critical for robust understanding. The significant improvements, particularly in tasks requiring prediction of future behavior or inference of implicit preferences, demonstrate that a ToM is not merely beneficial but essential for building adaptable and psychologically plausible AI in e-commerce.

\subsection{Ablation Studies on BDI Reasoning Chain Infusion Methods}
To establish the most effective method for integrating Theory of Mind, we ablate different strategies for infusing the BDI reasoning chain into the training pipeline, as shown in Table~\ref{tab:Ablation_model_performance}. The results reveal a critical principle: BDI is most powerful when integrated as an explicit reasoning step during supervised fine-tuning, not merely as a reward signal. Our optimal method, \textit{SFT+BDI w/ GRPO}, where the model learns to generate the BDI chain as part of its answer during SFT and is then aligned via GRPO, matches or exceeds the performance of the baseline (i.e., \textit{SFT+GRPO}) on all tasks. This demonstrates that learning to articulate the user's mental states is foundational for subsequent policy optimization. 
Furthermore, to isolate BDI's psychological benefits from generic reasoning and eliminate reasoning length as a confounding factor, we compare BDI against two generic neutral CoT variants distilled from Claude 3.7: length-matched (\textit{Neutral CoT}) and unconstrained (\textit{NLC-Neutral CoT}). Comparing \textit{SFT+GRPO+BDI} with these two neutral CoT variants, we observe that simply allowing unconstrained generic reasoning does not improve performance over length-matched reasoning, and even degrades performance in several tasks. In contrast, integrating our BDI-structured chains yields consistent gains across tasks. These results confirm that the improvements do not stem from generating longer reasoning sequences, but from the structured, psychologically grounded BDI scaffold for customer behavior modeling.

\section{Conclusion}
This work introduces ECommerceToM, a benchmark and framework
that leverages Theory of Mind principles to create more generalizable solutions for customer behavior understanding. We also explored reinforcement fine-tuning models for six customer behavior-related tasks and observed significant improvements over traditional supervised fine-tuning methods.

\section*{Limitations}

\paragraph{LLM-Assisted Annotation Bias and Dataset Construction}
First, although ECommerceToM adopts a rigorous human-in-the-loop pipeline, candidate mental-state options and preliminary BDI reasoning chains were initially drafted using Claude 3.7 to constrain the semantic search space and ensure taxonomic consistency. While this LLM-assisted design significantly improves scalability, it may still introduce latent stylistic or reasoning biases inherited from the assisting model. 

To actively mitigate this issue, we incorporated four key safeguards: (1) strict human-in-the-loop oversight, where annotators retained full autonomy to edit, reject, or rewrite suggestions; (2) independent multi-annotator verification, where three annotators resolved discrepancies to consensus, yielding high inter-annotator agreement (Fleiss’s $\kappa = 80.03\%$ for BDI labels and $80.87\%$ for reasoning chains); (3) diversity-promoting prompting during candidate generation to prevent response uniformity and model-induced bias; and (4) evaluation split isolation, restricting LLM-assisted candidate generation strictly to the training set to prevent evaluation contamination on the IND and OOD test splits.

\paragraph{Scalability and Generalization of Experimental Setting}
Second, although we evaluate our framework across six diverse e-commerce tasks and both IND/OOD settings, our experiments are still limited to a relatively constrained set of model scales and domains. Due to computational constraints, we do not extensively study larger frontier-scale models or broader real-world commercial environments involving multimodal signals, long-term user interactions, or dynamically evolving customer preferences. Future research could investigate whether the proposed BDI-enhanced reinforcement fine-tuning framework generalizes to larger-scale recommendation systems, multilingual settings, and more realistic interactive e-commerce scenarios.

\paragraph{Subjectivity in Mental-State Annotation}
Third, mental-state annotation in e-commerce inherently involves subjective interpretation. Even with detailed annotation guidelines, annotator training, and iterative refinement procedures, inferring latent beliefs, desires, and intentions from observable customer behavior remains a challenging problem. As a result, some ambiguity may persist in the annotated reasoning chains, particularly for complex or underspecified customer scenarios.

\section*{Ethics Statement}
In this work, we conformed to recognized privacy practices and rigorously followed the data usage policy. This paper introduces benchmark offer a multi-dimensional assessment of mental states (i.e., desires, beliefs, and intentions) to systematically evaluate how effectively LLMs can model customer psychology across diverse tasks of e-commerce. We conduct a human evaluation to strictly assess personally identifiable information or offensive content. Therefore, we can foresee no immediate social consequences or ethical issues as we do not introduce social/ethical bias into the model or amplify any bias from the data. Moreover, the license of these datasets allows us to modify the data for evaluation and research, and this fulfills their intended use.

\paragraph{Resource Copyright} This work presents a new resource: ECommerceToM, which is an extension of the ECInstruct benchmark. The data sources are publicly available for free, and we do not add any additional requirements for accessing our resources. We will highlight the sources of our data and ask users to cite the original papers when they use our extended versions for research.



\bibliography{custom}

\appendix

\section{Appendix for ECommerceToM} \label{sec:appendix_EToM}

\subsection{Appendix for ECInstruct Task Definition} \label{sec:appendix:preprocessing:pu}
Table~\ref{tbl:task_data} summarizes the task definitions, evaluation metrics, data sources for each task, and their OOD test settings, if any. To pursue adherence to data usage requirements, the licenses of ECInstruct data sources are shown in Table~\ref{tbl:license_data} for ensuring their permission to publish. The definition and evaluation metric are displayed by the following.

\begin{table*}[ht]
  \centering
  \vspace{2pt}
  \footnotesize
  \begin{threeparttable}
      \begin{tabular}{
	@{\hspace{0pt}}l@{\hspace{10pt}}
	@{\hspace{0pt}}l@{\hspace{5pt}}
	@{\hspace{5pt}}p{0.35\textwidth}@{\hspace{5pt}}
	@{\hspace{5pt}}p{0.1\textwidth}@{\hspace{5pt}}
	@{\hspace{5pt}}p{0.15\textwidth}@{\hspace{5pt}}	
	@{\hspace{5pt}}p{0.25\textwidth}@{\hspace{0pt}}	
      }
      \toprule
      & Task & Definition  & Type & Metrics & Data \\

	\midrule	
	\parbox[t]{2mm}{\multirow{8.5}{*}{\rotatebox[origin=c]{90}{}}}
        & \multirow{3}{*}{PRP}
       & Given the titles of two products, predict their relation from \textit{``also buy", ``also view"}, and \textit{``similar"}.
       & Multi-class classification
       & accuracy, macro precision, macro recall, \underline{macro F1}
       & Amazon Review 2018~\cite{ni2019justifying}; 
       \textbf{OOD}: Tools category\\
       \cmidrule(lr){2-6}
       
       &\multirow{3}{*}{SA}
       & Given a product review by a user, identify the sentiment that the user expressed on the product.
       & Multi-class classification
       & accuracy, macro precision, macro recall, \underline{macro F1}
       & Amazon Review 2018~\cite{ni2019justifying}; \textbf{OOD}: Tools category\\
       \cmidrule(lr){2-6}
       & \multirow{5}{*}{SR}
       & Given the interactions of a user over the products, predict the next product that the user would be interested in.
       & Ranking
       & \underline{HR@1}
       & Amazon Review 2018~\cite{ni2019justifying} and Amazon Review 2014~\cite{he2016ups, mcauley2015image}; \textbf{OOD}: Tools category\\
	\cmidrule(lr){2-6}
	\parbox[t]{2mm}{\multirow{11}{*}{\rotatebox[origin=c]{90}{}}}
       &\multirow{3}{*}{MPC}
       & Given a query and a product title, predict the relevance between the query and the product.
       & Multi-class classification
       & accuracy, macro precision, macro recall, \underline{macro F1}
       & Shopping Queries Dataset~\cite{reddy2022shopping} \\
       \cmidrule(lr){2-6}
       & \multirow{4}{*}{PSI}
       & Given a user query and a potentially relevant product, predict if the product can serve as a substitute for the user’s query.
       & Binary \mbox{classification}
       & accuracy, precision, recall, \underline{F1}, specificity, negative prediction rate
       & Shopping Queries Dataset~\cite{reddy2022shopping}\\
       \cmidrule(lr){2-6}
       & \multirow{3}{*}{QPR}
       & Given a user query and a list of potentially relevant products to the query, rank the products according to their relevance to the query.
       & Ranking
       & \underline{NDCG}$^{[1]}$
       & Shopping Queries Dataset~\cite{reddy2022shopping}\\
      \bottomrule
      \end{tabular}
  \caption{Tasks and ECInstruct Datasets.  \underline{Underline} indicates the primary metrics. Higher values of the primary metrics indicate better model performance. \textbf{OOD} refers to the out-of-domain product category/attributes.
      [1] NDCG: normalized discounted cumulative gain~\cite{wang2013theoretical}.}
  \label{tbl:task_data}
  \end{threeparttable}
\end{table*}

\begin{table*}[!ht]
  \vspace{2pt}
  \centering
  \footnotesize
  \begin{threeparttable}
      \begin{tabular}{
        @{\hspace{2pt}}l@{\hspace{4pt}}
        @{\hspace{4pt}}l@{\hspace{3pt}}
        @{\hspace{3pt}}l@{\hspace{0pt}}
      }
      \toprule
      Dataset & License Type & Source \\
      \midrule
      Amazon-Google Products & CC-by-4.0 & \href{{https://dbs.uni-leipzig.de/research/projects/benchmark-datasets-for-entity-resolution}}{https://dbs.uni-leipzig.de/research/projects/benchmark-datasets-for-entity-resolution} \\
      Amazon Review & Not Specified & \href{https://cseweb.ucsd.edu/~jmcauley/datasets.html#amazon_reviews}{https://cseweb.ucsd.edu/\~jmcauley/datasets.html\#amazon\_reviews} \\
      AmazonQA & Not Specified & \href{https://github.com/amazonqa/amazonqa}{https://github.com/amazonqa/amazonqa} \\
      Shopping Queries Dataset & Apache License 2.0 & \href{https://github.com/amazon-science/esci-data}{https://github.com/amazon-science/esci-data} \\
      
      \bottomrule
      \end{tabular}
  \caption{Details of Data Source License}
  \label{tbl:license_data}
  \end{threeparttable}
\end{table*}

\subsubsection{Product Relation Prediction (PRP)}
\label{sec:appendix:preprocessing:irp}

\paragraph{Definition:} Given the titles of two products, predict their relation. Studying the relations between products can help models generate better results when conducting other e-commerce tasks such as recommendations.
    
\paragraph{Evaluation Metrics:} With three different relations in this task, accuracy, macro precision, macro recall, and macro F1 are employed as metrics. 
Meanwhile, macro F1 is used as the primary metric for combining evaluation results of different labels and providing a comprehensive measurement of the model performances.
    
\paragraph{Example:} 
    \begin{itemize}
        \item {\small \texttt{Input: }}
            \begin{itemize}
                \item {\small \texttt{Product 1: Monoprice 11952 Polyurethane Replacement Ear Pads for PID 8323 type Headphones - Red}}
                \item {\small \texttt{Product 2: Monoprice Hi-Fi Light Weight Over the Ear Headphones - Black with a 50mm driver and a 47in 3.5mm cable for Apple iPhone iPod Android Smartphone Samsung Galaxy Tablets MP3}}
            \end{itemize}
        \item {\small \texttt{Options:}}
            \begin{itemize}
                \item {\small \texttt{A. Users who view product 1 may also buy product 2.}}
                \item {\small \texttt{B. Users who view product 1 may also view product 2.}}
                \item {\small \texttt{C. The product 1 is similar with the product 2.}}
            \end{itemize}
        \item {\small \texttt{Output:}}
            \begin{itemize}
                \item {\small \texttt{B}}
            \end{itemize}
    \end{itemize}
    Note that in the above example, the relation of Product 1 and Product 2 is \textit{also\_view}.

\subsubsection{Sentiment Analysis (SA)}
\label{sec:appendix:preprocessing:sa}

    \paragraph{Definition:} Given a product review by a user, identify the sentiment that the user expressed on the product. The task will help models understand what sentiment users express and recommend more proper products to the user
    
    \paragraph{Evaluation Metrics:} With five different labels in the SA task, accuracy, macro precision, macro recall, and macro F1 are employed as metrics. macro F1 is used as the primary metric.
    \paragraph{Example:} 
        \begin{itemize}
            \item {\small \texttt{Input: }}
                \begin{itemize}
                    \item {\small \texttt{This is really perfect for my kids who have a thick hair. I cam be able to create a beautiful hair bun with them. I would like to recommend this to all.}}
                \end{itemize}
            \item {\small \texttt{Options:}}
                \begin{itemize}
                    \item {\small \texttt{A. Very positive}}
                    \item {\small \texttt{B. Positive}}
                    \item {\small \texttt{C. Neutral}}
                    \item {\small \texttt{D. Negative}}
                    \item {\small \texttt{E. Very negative}}
                \end{itemize}
            \item {\small \texttt{Output:}}
                \begin{itemize}
                    \item {\small \texttt{A}}
                \end{itemize}
        \end{itemize}
        The user from the above example expressed a very positive sentiment in the review.

\subsubsection{Sequential Recommendation (SR)}
\label{sec:appendix:preprocessing:sr}
    \paragraph{Definition:} Given the interactions of a user over the products, predict the next product that the user would be interested in. By learning on this task, the models will have a comprehensive view of user preferences, which enables models to cater to users' future needs.

    \paragraph{Evaluation Metrics:} We evaluate the SR task on hit rate at top 1 (HR@1), which is a popular metric in sequential recommendation and measures if the top-ranked product matches the ground-truth user interaction. HR@1 also serves as the primary metric in this task.

    \paragraph{Example:} 
        \begin{itemize}
            \item {\small \texttt{Input: }}
                \begin{itemize}
                    \item {\small \texttt{1st: M-Edge Latitude Kindle Jacket, Pink (Fits Kindle Keyboard). Electronics. Computers \& Accessories. M-Edge.}}
                    \item {\small \texttt{2nd: Marware jurni Kindle Fire Case Cover, Black (will not fit HD or HDX models). Electronics. Computers \& Accessories. Marware.}}
                    \item {\small \texttt{3rd: NETGEAR AC1600 Dual Band Wi-Fi Gigabit Router (R6250). Electronics. Computers \& Accessories. NETGEAR.}}
                    \item {\small \texttt{4th: iMBAPrice 110014-1 (1-Pack) Glod Plated 2.4 Ghz 3-Way Coaxial Cable Splitter F-Type Screw for Video Satellite Splitter/VCR/Cable Splitter/TV Splitter/Antenna Splitter/RG6 Splitter. Electronics. Accessories \& Supplies...}}
                \end{itemize}
            \item {\small \texttt{Options:}}
                \begin{itemize}
                    \item {\small \texttt{A: T POWER 9v~12v (6.6ft Long Cable) Ac Dc Adapter Compatible with X Rocker Pro Series H3 51259 Video Gaming Chair 51231,51396 \& V Rocker 5130301...}}
                    \item {\small \texttt{B: Boys Floatsafe Flotie Soft Fabric Armbands Floatie Blue For Kids Ages 1 To 3. Floatsafe Floatie}}
                    \item {\small \texttt{C: Anker iPhone Charger, Powerline Lightning Cable (3ft), MFi Certified for iPhone Xs/XS Max/XR/X}}
                    \item {\small \texttt{D: Curtain Drapery Rod w/brackets Small - Wrought Iron Hand Made. Home \& Kitchen. Home Dcor. Hand Crafted \& American Made!}}
                    \item {\small \texttt{\dots}}
                    \item {\small \texttt{T: Lorex ACCMIC1 Indoor Audio Microphone Accessory for Surveillance DVR's (Black). Electronics. Camera \& Photo. Lorex}}
                \end{itemize}
            \item {\small \texttt{Output:}}
                \begin{itemize}
                    \item {\small \texttt{A}}
                \end{itemize}
        \end{itemize}
        Given the interactions shown in the above input, the next product of user's interest for this user is C: Anker iPhone Charger, Powerline Lightning Cable (3ft), MFi Certified for iPhone Xs/XS Max/XR/X

\subsubsection{Multi-class Product Classification (MPC)}
\label{sec:appendix:preprocessing:mpc}

    \paragraph{Definition:} Given a query and a product title, predict the relevance between the query and the product (\emph{Exact, Substitute, Complement, Irrelevant}). This task helps models learn the fine-grained relevance between queries and products, promoting better recommendation results.
 
    \paragraph{Evaluation Metrics:} Accuracy, macro precision, macro recall, and macro F1 are employed as metrics. Accuracy is used as the primary metric in the MPC task.
    \paragraph{Example:} 
        \begin{itemize}
            \item {\small \texttt{Input: }}
                \begin{itemize}
                    \item {\small \texttt{Query: aj1 black and white}}
                    \item {\small \texttt{Product: Nike Men's Air Jordan 1 Low White/Gym Red, White/Gym Red/Black, 9}}
                \end{itemize}
            \item {\small \texttt{Options:}}
                \begin{itemize}
                    \item {\small \texttt{A: The product is relevant to the query, and satisfies all the query specifications.}}
                    \item {\small \texttt{B: The product is somewhat relevant. It fails to fulfill some aspects of the query but the product can be used as a functional substitute.}}
                    \item {\small \texttt{C: The product does not fulfill the query, but could be used in combination with a product exactly matching the query.}}
                    \item {\small \texttt{D: The product is irrelevant to the query.}}
                \end{itemize}
            \item {\small \texttt{Output:}}
                \begin{itemize}
                    \item {\small \texttt{B}}
                \end{itemize}
        \end{itemize}
        In the above example, the product serves as a substitute for the product described in the query.

\subsubsection{Product Substitute Identification (PSI)}
\label{sec:appendix:preprocessing:psi}

\paragraph{Definition:} Given a user query and a potentially relevant product, predict if the product can serve as a substitute for the user’s query.

\paragraph{Evaluation Metrics:} For this binary classification task, we use precision (positive prediction rate), recall (sensitivity), F1, specificity (recall of negative labels), negative prediction rate (NPR, precision of negative labels), and accuracy as metrics. We choose F1 as the primary metric.
\paragraph{Example:} 
    \begin{itemize}
        \item {\small \texttt{Input: }}
            \begin{itemize}
                \item {\small \texttt{Query: fissler magic smooth-edge can opener}}
                \item {\small \texttt{Product: KUKINO Manual Can Opener, Multifunction Handheld Food Grade Stainless Steel Can Openers, Black.}}
            \end{itemize}
        \item {\small \texttt{Output:}}
            \begin{itemize}
                \item {\small \texttt{No}}
            \end{itemize}
    \end{itemize}
    The product does not serve as a substitute for the query in the above example.

\subsubsection{Query-product Ranking (QPR)}
\label{sec:appendix:preprocessing:qpr}

\paragraph{Definition:} Given a user query and a list of potentially relevant products to the query, rank the products according to their relevance to the query.

\paragraph{Evaluation Metrics:} We evaluate this task using normalized discounted cumulative gain (NDCG)~\cite{wang2013theoretical}, which is a prevalent evaluation metric for assessing the ranking quality in the existing literature. NDCG is also used as the primary metric in this task.
\paragraph{Example:} 
    \begin{itemize}
        \item {\small \texttt{Input: }}
            \begin{itemize}
                \item {\small \texttt{Query: high heel shoe chair}}
                \item {\small \texttt{Product A: ORE International HBB1826 High Heel Shoe Display with Hooks Jewelry Box, Cheetah Print.}}
                \item {\small \texttt{Product B: Coconut Float Red High Heel Gigantic Pool Float for Adults, 91.}}
                \item {\small \texttt{Product C: Wildkin Kids Wooden Bench Seat with Storage for Boys and Girls, Toy Box Bench Seat Features Safety Hinge, Backrest, and Two Carrying Handles, Measures 32 x 15.5 x 27 Inches (Wild Side) (LOD71001).}}
            \end{itemize}
        \item {\small \texttt{Output:}}
            \begin{itemize}
                \item {\small \texttt{A, C, B}}
            \end{itemize}
    \end{itemize}
    In the above example, Product A is more relevant to the query than Product C, and Product C is more relevant than Product B.

\begin{table*}[t]
    \centering
    \small
    \renewcommand{\arraystretch}{1.2}
    \begin{tabularx}{\linewidth}{|>{\bfseries}l|X|}
        \hline
        \rowcolor{gray!15} \textbf{Desire} & \textbf{Definition} \\
        \hline
        Physical Exercise & Drive for physical activity and movement. \\
        \hline
        Eating & Desire to eat. \\
        \hline
        Order & Desire to organize (including desire for ritual). \\
        \hline
        Saving & Desire to collect, value of frugality. \\
        \hline
        Tranquility & Desire to avoid anxiety, fear. \\
        \hline
        Romance & Desire for sex (including courting). \\
        \hline
        Family & Desire to raise own children. \\
        \hline
        Acceptance & Desire for approval. \\
        \hline
        Social Contact & Desire for peer companionship (desire to play). \\
        \hline
        Independence & Desire to be autonomous. \\
        \hline
        Vengeance & Desire to get even (including desire to compete, to win). \\
        \hline
        Honor & Desire to obey a traditional moral code. \\
        \hline
        Power & Desire to influence (including leadership; related to mastery). \\
        \hline
        Status & Desire for social standing. \\
        \hline
        Curiosity & Desire for knowledge. \\
        \hline
        Idealism & Desire to improve society (including altruism, justice). \\
        \hline
    \end{tabularx}
    \caption{Reiss’s 16 Basic Desires}
    \label{tab:reiss_definitions}
\end{table*}

\subsection{ECommerceToM Annotation} \label{data_annotation_template}
\begin{figure*}[ht]
    \centering
    \includegraphics[width=0.8\textwidth]{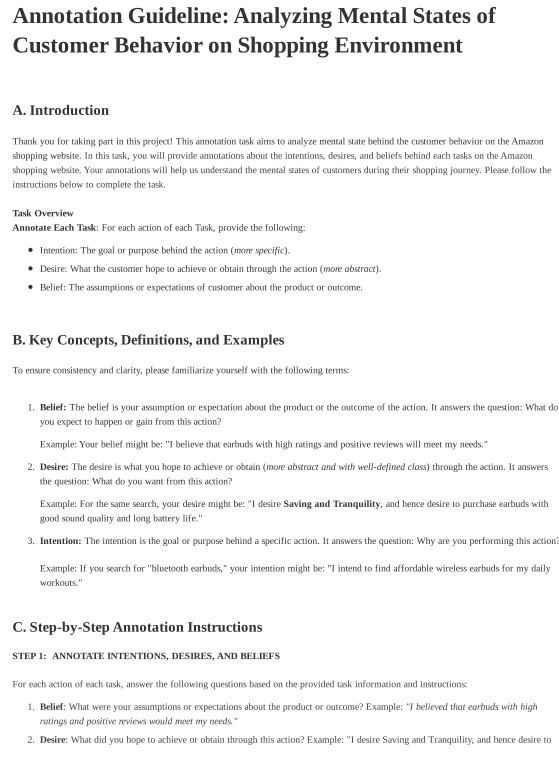}
    \caption{Part 1: The annotation guideline and annotated example.}
    \label{fig:Annotation_BackGround_1}
\end{figure*}

\begin{figure*}[ht]
    \centering
    \includegraphics[width=0.8\textwidth]{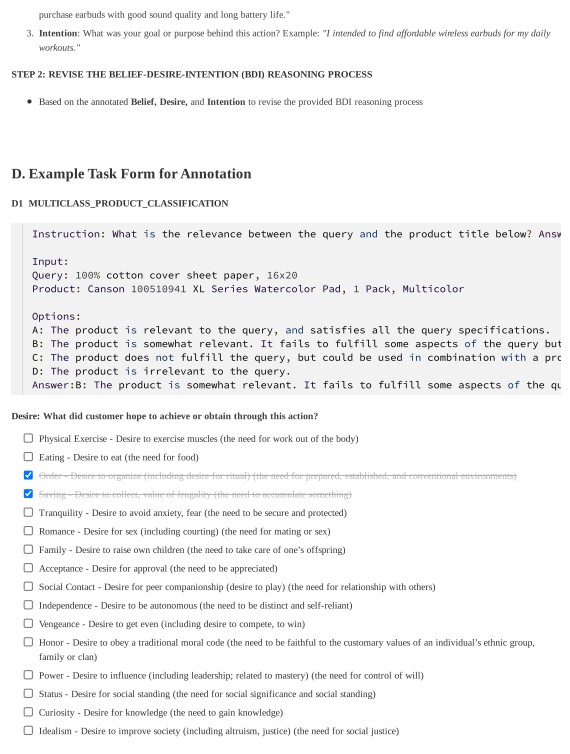}
    \caption{Part 2: The annotation guideline and annotated example.}
    \label{fig:Annotation_BackGround_2}
\end{figure*}

\begin{figure*}[ht]
    \centering
    \includegraphics[width=0.8\textwidth]{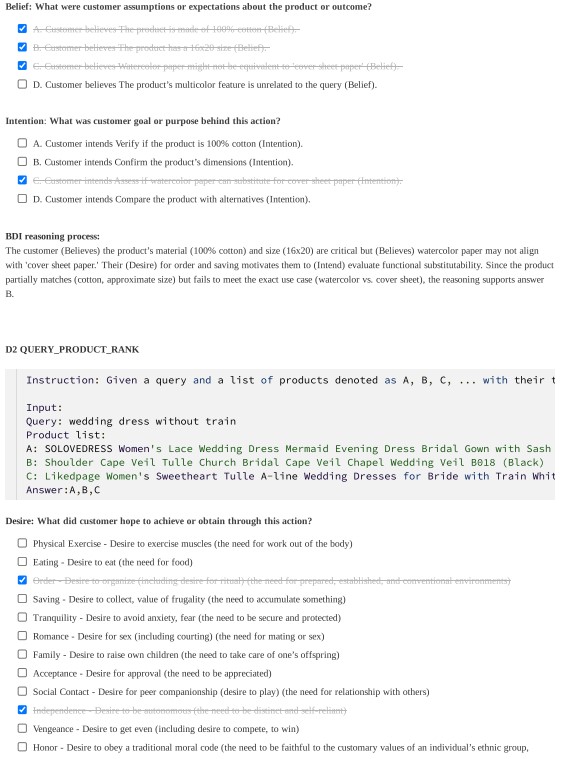}
    \caption{Part 3: The annotation guideline and annotated example.}
    \label{fig:Annotation_BackGround_3}
\end{figure*}

\begin{figure*}[ht]
    \centering
    \includegraphics[width=0.8\textwidth]{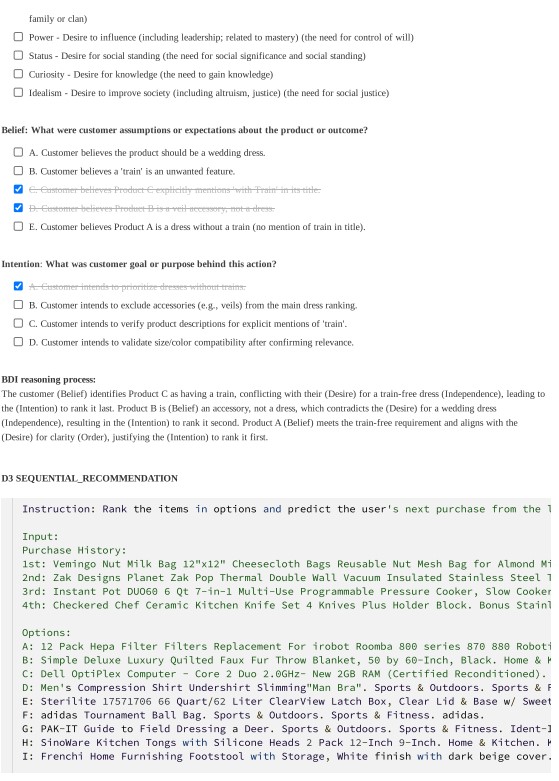}
    \caption{Part 4: The annotation guideline and annotated example.}
    \label{fig:Annotation_BackGround_4}
\end{figure*}

\begin{figure*}[ht]
    \centering
    \includegraphics[width=0.8\textwidth]{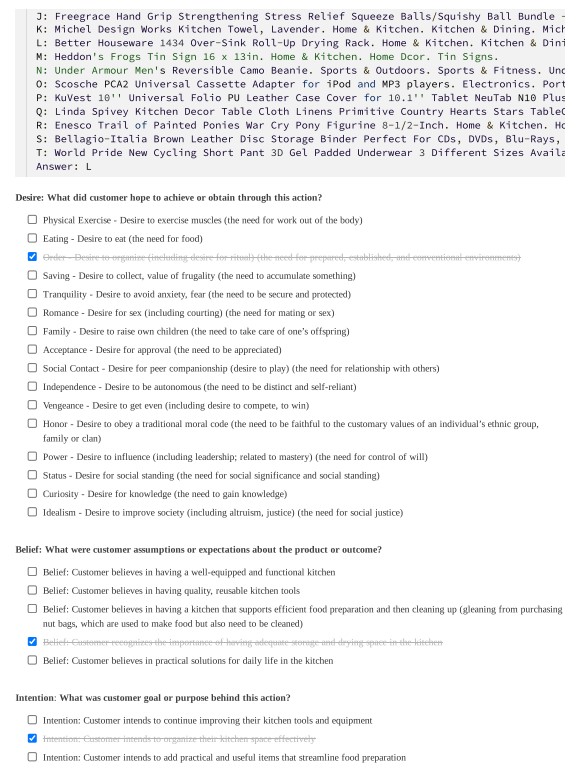}
    \caption{Part 5: The annotation guideline and annotated example.}
    \label{fig:Annotation_BackGround_5}
\end{figure*}

\begin{figure*}[ht]
    \centering
    \includegraphics[width=0.8\textwidth]{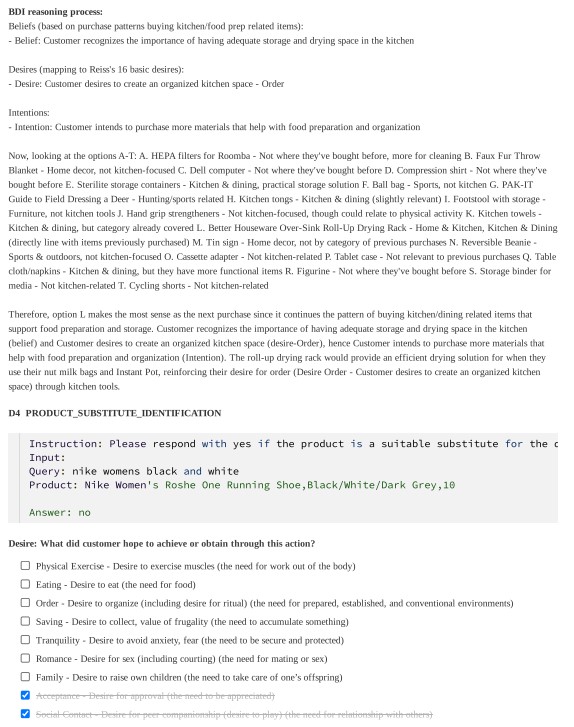}
    \caption{Part 6: The annotation guideline and annotated example.}
    \label{fig:Annotation_BackGround_6}
\end{figure*}

\begin{figure*}[ht]
    \centering
    \includegraphics[width=0.8\textwidth]{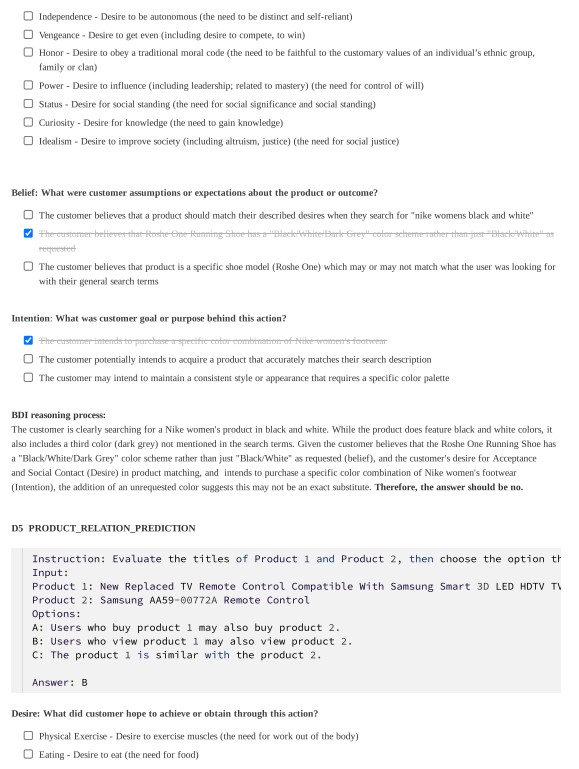}
    \caption{Part 7: The annotation guideline and annotated example.}
    \label{fig:Annotation_BackGround_7}
\end{figure*}

\begin{figure*}[ht]
    \centering
    \includegraphics[width=0.8\textwidth]{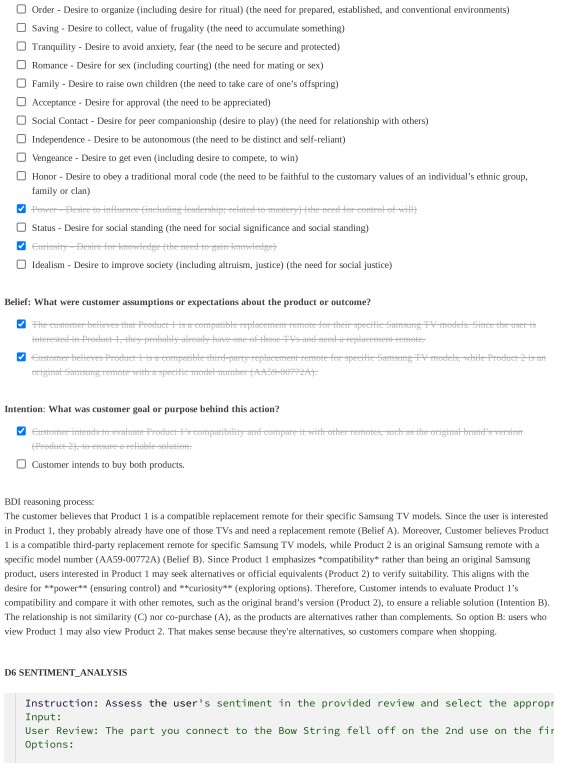}
    \caption{Part 8: The annotation guideline and annotated example.}
    \label{fig:Annotation_BackGround_8}
\end{figure*}

\begin{figure*}[ht]
    \centering
    \includegraphics[width=0.8\textwidth]{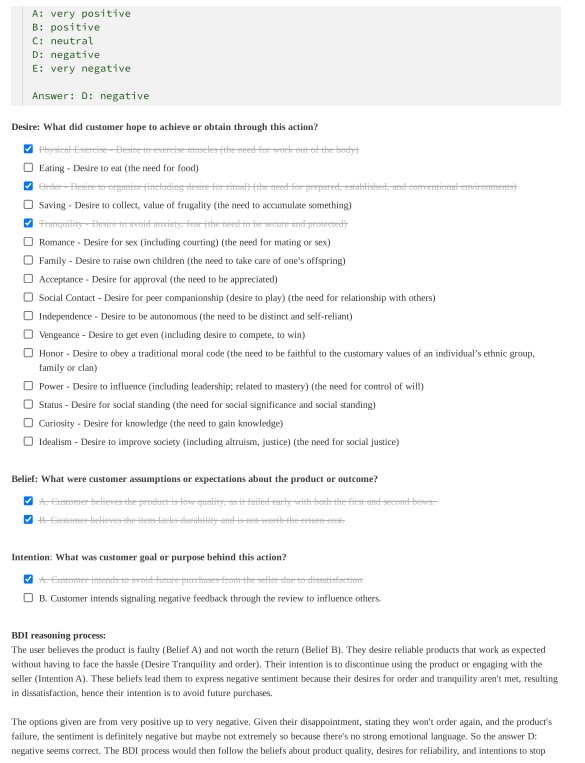}
    \caption{Part 9: The annotation guideline and annotated example.}
    \label{fig:Annotation_BackGround_9}
\end{figure*}

\begin{figure*}[ht]
    \centering
    \includegraphics[width=0.8\textwidth]{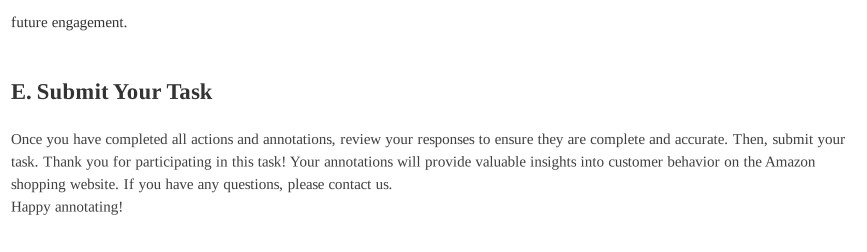}
    \caption{Part 10: The annotation guideline and annotated example.}
    \label{fig:Annotation_BackGround_10}
\end{figure*}

In this section, we showcase our annotation instructions and templates used for annotation. The annotation instruction and annotation template are presented in Figure~\ref{fig:Annotation_BackGround_1}, ~\ref{fig:Annotation_BackGround_2}, ~\ref{fig:Annotation_BackGround_3}, ~\ref{fig:Annotation_BackGround_4}, ~\ref{fig:Annotation_BackGround_5},~\ref{fig:Annotation_BackGround_6},~\ref{fig:Annotation_BackGround_7},~\ref{fig:Annotation_BackGround_8},~\ref{fig:Annotation_BackGround_9}, and \ref{fig:Annotation_BackGround_10}. The detailed statistics and comparison with contemporary ToM datasets are shown in Table~\ref{tab:kappa}.

\subsection{Rationale and Bias Mitigation for LLM-Assisted Candidate Generation} \label{Bias_Mitigation}
To address concerns regarding potential bias introduced by model-generated labels, we outline the methodological rationale and multi-layered mitigation strategies employed during our annotation pipeline.

\paragraph{Rationale for LLM-Assisted Candidate Generation.}
Annotating complex mental states (such as Beliefs, Desires, and Intentions under the BDI framework) involves an unconstrained, highly combinatorial search space. Completely unconstrained open-ended annotation often leads to severe lexical variance, inconsistent granularity, and challenges in maintaining a standardized taxonomy across different annotators.
Drawing inspiration from recent state-of-the-art ToM benchmarks (e.g., OpenToM \citep{Xu2024OpenToMAC} and NegotiationToM \citep{DBLP:conf/emnlp/ChanJYDF0L0WS24}), we leverage Claude 3.7 strictly as an annotation assistant rather than a final label. The model's role is restricted to generating structured candidate mental-state options and initial reasoning drafts to narrow the search space, thereby accelerating human annotation efficiency while maintaining semantic coverage.

\paragraph{Mitigation Strategies for LLM Bias.}
To mitigate bias introduced by Claude 3.7 or prevent annotators from overlooking alternative interpretations, our framework integrates both procedural safeguards and prompt-level mitigation techniques:

{\begin{itemize}[leftmargin=*]
\item \textbf{Strict Human-in-the-Loop Verification}: Claude-generated options are presented to annotators only as suggestions. Annotators retain full editorial autonomy to accept, modify, reject, or completely rewrite any candidate label based strictly on the context and annotation guidelines.

\item  \textbf{Multi-Annotator Independent Review}: Every instance is independently reviewed by three human annotators. Disagreements are resolved through iterative discussion until absolute consensus is reached. This process yielded high inter-annotator agreement (Fleiss’ $\kappa = 80.03\%$ for BDI dimensions and $\kappa = 80.87\%$ for reasoning chains), confirming that the final dataset reflects rigorous human consensus rather than unverified model outputs.

\item  \textbf{Diversity-Promoting Prompting}: During candidate generation, Claude 3.7 is prompted with strict constraints (e.g., forcing the generation of mutually exclusive hypotheses, counter-intuitive alternatives, and diverse psychological motivations) to prevent response uniformity and model-induced bias.

\item  \textbf{Transparent Limitation Reporting}: While candidate generation significantly streamlines the pipeline, we explicitly acknowledge remaining stylistic or subtle framing biases as a limitation in the main manuscript's discussion section, ensuring complete methodological transparency.

\end{itemize}}

\subsection{Blinded Re-annotation Study to Mitigate Potential Risk}\label{Mitigate_Potential_Risk}
To prevent contamination of the evaluation results, the annotated BDI reasoning chains and corresponding task answers are constructed exclusively for the training split during the annotation process. The IND and OOD evaluation sets remain completely untouched during both annotation and reinforcement fine-tuning, preventing information leakage from benchmark construction into evaluation.

Nevertheless, to further investigate the potential risk arising from access to task gold labels during BDI annotation, we conduct a blinded re-annotation study on a subset of ECommerceToM. Specifically, we re-annotate the 600 instances without providing annotators with the corresponding gold task labels and compare the resulting BDI annotations with those produced under the original annotation setting. This comparison examines whether the annotated Belief, Desire, and Intention states are substantially affected by the availability of the target labels. The two annotation sets exhibit high similarity, suggesting that withholding the gold task labels does not substantially alter the resulting BDI annotations on the evaluated subset. We quantify this consistency using an overlap rate, finding that 91\% of the BDI annotations overlap across the two annotation settings over 600 instances. These findings provide evidence that the BDI annotations are not strongly dependent on annotators' access to the task gold labels.

\begin{figure*}[ht]
    \centering
    \includegraphics[width=0.8\textwidth]{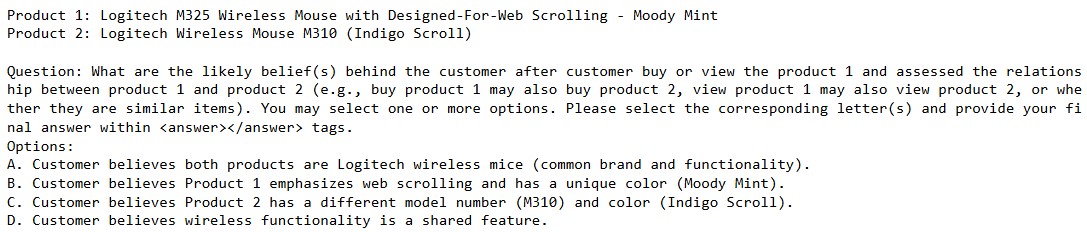}
    \caption{The prompt template and question example for the belief dimension in ECommerceToM (PRP Task).}
    \label{fig:belief_prompt}
\end{figure*}

\begin{figure*}[ht]
    \centering
    \includegraphics[width=0.8\textwidth]{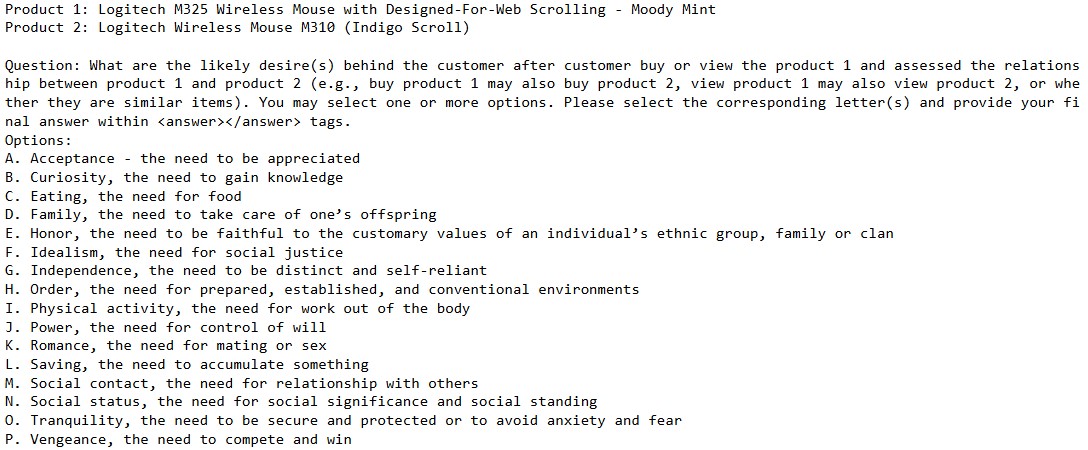}
    \caption{The prompt template and question example for the desire dimension in ECommerceToM (PRP Task).}
    \label{fig:desire_prompt}
\end{figure*}

\begin{figure*}[ht]
    \centering
    \includegraphics[width=0.8\textwidth]{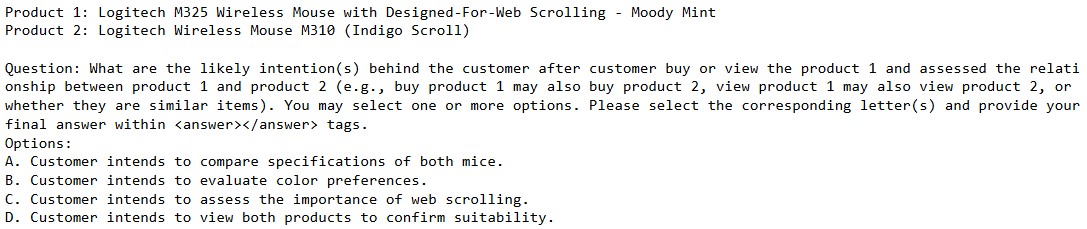}
    \caption{The prompt template and question example for the intention dimension in ECommerceToM (PRP Task).}
    \label{fig:intention_prompt}
\end{figure*}

\begin{figure*}[ht]
    \centering
    \includegraphics[width=0.8\textwidth]{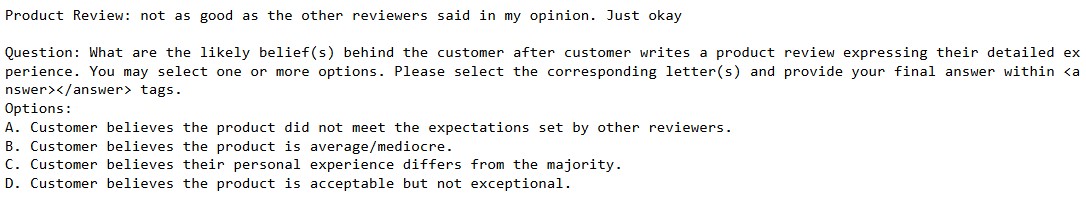}
    \caption{The prompt template and question example for the belief dimension in ECommerceToM (SA Task).}
    \label{fig:SA_belief_prompt}
\end{figure*}

\begin{figure*}[ht]
    \centering
    \includegraphics[width=0.8\textwidth]{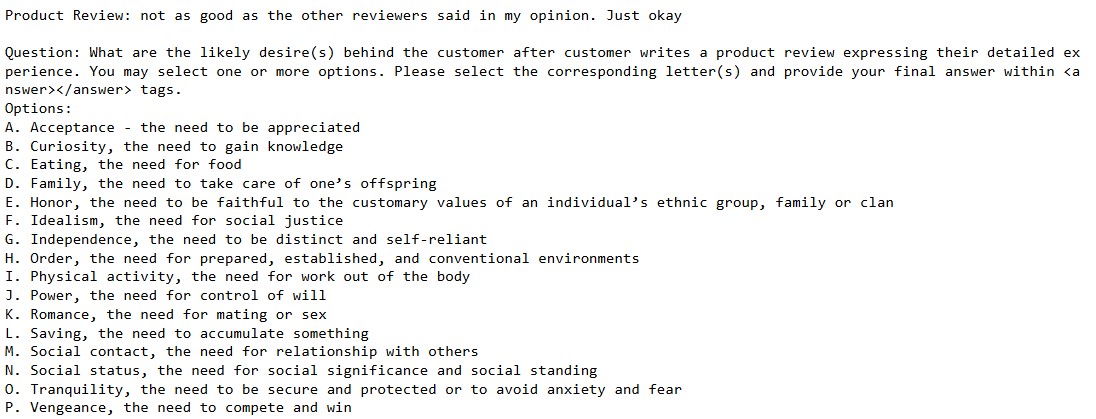}
    \caption{The prompt template and question example for the desire dimension in ECommerceToM (SA Task).}
    \label{fig:SA_desire_prompt}
\end{figure*}

\begin{figure*}[ht]
    \centering
    \includegraphics[width=0.8\textwidth]{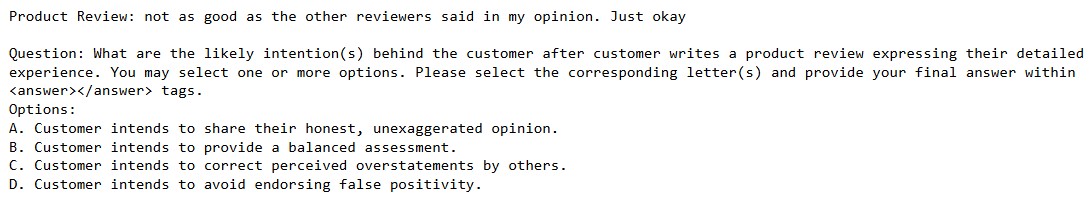}
    \caption{The prompt template and question example for the intention dimension in ECommerceToM (SA Task).}
    \label{fig:SA_intention_prompt}
\end{figure*}

\begin{table}[!t]
\small
\centering
\setlength\tabcolsep{4pt}
\scalebox{0.7}{
\begin{tabular}{lcccccc}
\toprule
             & Total\#Questions    & Belief  & Desire  & Intention  &  Avg.Dataset\\
\midrule 
ECommerceToM & 9,000               & 3,000   & 3,000    & 3,000     & -\\ 
\midrule 
Fleiss Kappa & -              & 80.07   & 77.10    & 82.92     &  80.03\\
\bottomrule
\end{tabular}
}
\caption{Statistics of ECommerceToM and Fleiss Kappa (\%) of ECommerceToM across various BDI tasks. The Fleiss Kappa for the BDI reasoning process is 80.87\%.}
\label{tab:kappa}
\end{table}

\section{Appendix for Related Works}\label{Appendix_for_Related_Works}
\subsection{Related Works for Theory of Mind}\label{sec:Related_Works_for_Theory_of_Mind}
In recent years, benchmarks for evaluating large language models' Theory of Mind capabilities have become a crucial area of artificial intelligence research. The roots of this work can be traced back to classic psychological experiments, such as the Sally-Anne test \cite{BaronCohen1985DoesTA}, and have continually evolved to explore more complex aspects of ToM. Early significant contributions include the ToM-bAbi dataset \cite{Grant2017HowCM}, which focused on assessing false beliefs and was later improved by \citet{DBLP:conf/emnlp/LeBN19} into the more comprehensive ToMi dataset. These early works laid the foundation for subsequent research, prompting the emergence of more advanced benchmarks.

Researchers developed a series of more complex evaluation tools based on this foundation. For instance, T4D \cite{Zhou2023HowFA} specifically assesses N-ToM capabilities in AI assistants, while Hi-ToM \cite{He2023HITOMAB} explores higher-order N-ToM concepts. These works significantly expanded our understanding of AI systems' ToM capabilities. Simultaneously, researchers also sought inspiration from classic human ToM tests, such as the Smarties test \cite{Gopnik1988ChildrensUO} and the Faux Pas test \cite{BaronCohen1999RecognitionOF}. These efforts led to the creation of multiple new datasets, including ToMChallenges \cite{Ma2023ToMChallengesAP}, BigToM \cite{Gandhi2023UnderstandingSR}, and FauxPas-EAI \cite{Shapira2023HowWD}, each targeting different aspects of N-ToM assessment.

Recognizing the need for more comprehensive evaluation methods, \cite{Jones2024ComparingHA} proposed EPITOME, a comprehensive benchmark that integrates various human ToM tests. Furthermore, researchers focused on assessing N-ToM capabilities in dialogue contexts, leading to benchmarks such as G-DRAGON \cite{Zhou2022ICD}, FANToM \cite{DBLP:conf/emnlp/0002SZ0K0S23}, and SOTOPIA \cite{Zhou2023SOTOPIAIE}. These works greatly enriched our methods for evaluating AI systems’ ToM capabilities. Extending evaluation beyond generative LLMs, Jev-ToM~\cite{chung2026jev} compares typed decision models with generative baselines on bounded ToM selection tasks drawn from nine benchmarks across six capability groups.

More recently, several new benchmarks have emerged to address limitations in previous ToM evaluations, offering more realistic and challenging scenarios. TOMBench \cite{Chen2024ToMBenchBT} provides a comprehensive framework with 31 social cognition abilities across 8 tasks. 
At the same time, OpenToM \cite{Xu2024OpenToMAC} focuses on natural narratives featuring characters with distinct personalities and intentions, testing models on psychological and physical mental states. Building on BigToM and OpenToM, MuSeToM~\cite{chan2026musetom} evaluates whether textual cues spanning six sensory categories justify a protagonist’s belief revision and whether models can identify the resulting updated belief.
MMToM-QA \cite{Jin2024MMToMQAMT} introduces multimodal evaluation, combining video and text inputs to assess ToM reasoning. Extending evaluation to sequential motivation reasoning, MultivationBench~\cite{DBLP:journals/corr/abs-2607-26465} assesses how models infer evolving motivations from accumulated visual and textual context, using Maslow’s hierarchy of needs and Reiss’s basic desires as psychological frameworks. NegotiationToM \cite{DBLP:conf/emnlp/ChanJYDF0L0WS24} explores multi-dimensional mental states in real-world negotiation dialogues.

Expanding into conversational recommender systems, RecToM~\cite{DBLP:conf/aaai/LiSD26} provides a benchmark for evaluating machine Theory of Mind in recommendation dialogues. To address cross-lingual generalization, XToM~\cite{DBLP:conf/acl/ChanYZZCSDCAFJN26} explores multilingual Theory of Mind for large language models. Furthermore, recent studies have advanced intrinsic alignment and structural reasoning: CoSToM~\cite{DBLP:conf/acl/LiSD26} investigates causal-oriented steering for intrinsic ToM alignment, while works like~\citeauthor{DBLP:conf/acl/TsvilodubKPHF26} provide evidence for the functional integration of ToM and pragmatic reasoning. Constrained Chain-of-ToM (CCoToM)~\cite{DBLP:conf/pricai/LinCSL24} structures ToM reasoning through explicit chains based on domain knowledge and causal relations between mental-state dimensions, using adaptive prompting constraints to improve consistency across these dimensions. Group dynamics are evaluated in GroupToM-Bench~\cite{DBLP:conf/acl/TangLHMZWLZYZ26} for benchmarking group ToM and nonlinear social emergence in MLLMs. In cooperative game settings, LLM-Hanabi~\cite{DBLP:journals/corr/abs-2510-04980} evaluates ToM and the inference of partners’ rationales under imperfect information, examining their relationship with collaborative game performance.

Additionally, recent findings explore safety, reinforcement learning, and prosocial behavior through a ToM lens. \citeauthor{DBLP:conf/acl/ShiZZK26} introduces a ToM-grounded dataset and model for context-dependent dangerous speech, while~\citeauthor{DBLP:conf/acl/SarangiS26} investigates generalization through false-belief tasks. Other works examine agent intelligence and prosocial interventions, including infusing theory of mind into socially intelligent LLM agents~\cite{DBLP:conf/acl/HwangYCWS26}, ProToM~\cite{DBLP:conf/acl/BortolettoZYSB26} on promoting prosocial behavior via ToM-informed feedback, ToM-Synth~\cite{DBLP:conf/acl/HouHLWLMSLL26} on scaling robust ToM via structured social units, and empirical evaluations on human-AI interactions~\cite{DBLP:conf/acl/GongCLZLQFX26}.

\subsection{Appendix for Reinforcement Learning for E-commerce}\label{sec:Related_Works_for_RL}
Prior to the emergence of large language models, reinforcement learning has been extensively applied to recommendation systems to optimize long-term user engagement and sequential decision-making. These approaches typically formulate the recommendation problem as a Markov Decision Process (MDP), where agents learn optimal policies from historical user interaction sequences \citep{wang2020kerl, zhao2018recommendations}. Representative works include \cite{liu2023exploration}, which extend Deep Deterministic Policy Gradient (DDPG) to session-based recommendation, and \cite{xin2020self}, which propose self-supervised RL frameworks using Soft Q-Network (SQN) and Soft Actor-Critic (SAC). To address sparse reward signals, subsequent research has incorporated techniques such as negative sampling, contrastive learning, and sophisticated reward modeling \citep{ren2023contrastive,xin2022supervised,xin2022rethinking}.

The integration of reinforcement learning with large language models for recommendation tasks has gained increasing attention. \cite{jeong2023factual} pioneered the application of Reinforcement Learning from Human Feedback (RLHF)~\cite{DBLP:conf/nips/Ouyang0JAWMZASR22} to align language models with desirable properties such as factuality, personalization, and appeal in movie recommendation scenarios. However, their framework relies on reward models trained offline without real-time interaction with the recommendation system, following the traditional InstructGPT paradigm~\cite{DBLP:conf/nips/Ouyang0JAWMZASR22}. This offline approach limits adaptability to dynamic system feedback and may suffer from reward model misspecification or reward hacking. Recent efforts have attempted to incorporate recommendation system feedback more directly. \citet{sun2024rlrf4rec, lu2024aligning} explore integrating recommender systems (RecSys) signals but face significant limitations: the former restricts their approach to Direct Preference Optimization (DPO)~\cite{DBLP:conf/nips/RafailovSMMEF23} style offline preference tuning, which is prone to overfitting on static datasets, while the latter focuses on narrow scenarios such as sequential recommendation with fixed candidate sets, limiting generalizability. 

To bridge the gap between generative LLMs, reasoning, and recommendation, recent advancements leverage reinforcement fine-tuning and latent reasoning structures. For instance, ReRec~\cite{DBLP:conf/acl/HuangWNFL26} introduces a reasoning-augmented LLM-based recommendation assistant via reinforcement fine-tuning, while~\citeauthor{DBLP:conf/iclr/ZhangXZWFHC26} explores reinforced latent reasoning for LLM-based recommendation. Furthermore, orthogonal work in reinforcement optimization such as CLARity~\cite{DBLP:conf/acl/LinJWSF26} demonstrates how reasoning consistency alone can teach reinforced experts. Building upon these paradigms, our work explores a BDI-enhanced reinforcement fine-tuning framework that leverages annotated Belief-Desire-Intention structures to guide learning and enhance the cross-task transferability of LLMs in e-commerce environments.

\subsection{Related Works for LLMs}
\label{sec:Related_Works_for_LLMs}

Research on LLMs has investigated the development and assessment of capabilities in large language models (LLMs). Representative directions include improving model capabilities through knowledge distillation and dynamic model routing~\citep{DBLP:conf/emnlp/JiangCCW23,shi2025inferencedynamicsefficientroutingllms}, as well as evaluating their ability to perform different forms of reasoning and understanding. Prior studies have examined temporal, causal, and discourse-level reasoning~\citep{DBLP:conf/eacl/ChanCWJFLS24,DBLP:conf/acl/ChanLCLSWS23}, abductive and analogical reasoning across textual and multimodal contexts~\citep{DBLP:conf/ijcnlp/ChanLCCSWS23,DBLP:conf/emnlp/ChengQCFWCRGZSZ23,DBLP:journals/corr/abs-2510-10117}, and knowledge-grounded narrative and commonsense reasoning~\citep{DBLP:conf/coling/JiayangQC0SZ24,DBLP:conf/acl/0001FLS0XWBLJCS24}. Together, these efforts investigate how LLMs understand relationships, generate explanations, and leverage prior knowledge when solving reasoning-intensive tasks.

Another important line of research concerns the reliability of information processing and reasoning. Existing work has explored how LLMs handle conflicting evidence~\citep{DBLP:conf/emnlp/JiayangCZQZLS0L24}, verify information, and incorporate retrieved knowledge into their reasoning processes~\citep{DBLP:conf/emnlp/JiayangZLCLQS25,DBLP:journals/corr/abs-2506-18959,DBLP:journals/corr/abs-2507-09477}. Other studies have focused on quantifying and calibrating model uncertainty and confidence~\citep{DBLP:journals/corr/abs-2510-24505}. Complementary research has investigated structured information integration~\citep{DBLP:journals/corr/abs-2404-14215,DBLP:journals/corr/abs-2508-12257} and the evaluation of arguments with consideration of their intended audiences~\citep{DBLP:conf/ecai/ChanCLYJD0SWS24}. In addition to reasoning-related capabilities, research has also addressed deployment risks, including privacy leakage, privacy-preserving defenses, and vulnerabilities associated with backdoor attacks~\citep{DBLP:journals/corr/abs-2310-10383,DBLP:conf/acl/0003GLFH0CYYS24,DBLP:journals/corr/abs-2405-07667}.

Recent studies have advanced LLM-based e-commerce modeling through instruction tuning and multi-task benchmarks\citep{DBLP:conf/aaai/LiMWHJ0X0J24,DBLP:conf/icml/0009LC0N24,DBLP:conf/nips/JinLZ0GJLLSTWWX24}. More directly addressing customer mental states, SessionIntentBench~\cite{DBLP:journals/corr/abs-2507-20185} uses intention trees and session intention trajectories to evaluate customer intention-shift understanding through four tasks. Complementing this focus on intention dynamics, we introduce ECommerceToM, a benchmark incorporating Belief–Desire–Intention (BDI) annotations across six e-commerce tasks, and propose a BDI-enhanced reinforcement fine-tuning framework to promote structured mental-state reasoning and improve cross-task transferability in customer behavior prediction.

\section{Appendix For Experimental Setting}\label{sec:appendix_For_Experimental_Setting}

\subsection{Experimental Setup in ECommerceToM}~\label{sec:Baseline_models_ECommerceToM} 
In this work, we test 8 recent state-of-the-art large language models: Qwen-3-235b-a22b~\cite{qwen3}, GPT-OSS-120B~\cite{DBLP:journals/corr/abs-2508-10925}, Gemma-3-27b-it~\cite{DBLP:journals/corr/abs-2503-19786}, Llama-4-Maverick-17B-128E-Instruct~\cite{llama4}, Mistral-Medium-3-Instruct~\cite{Mistral3}, O4-mini~\cite{openai2025o4card}, Gemma-4-31B~\cite{DBLP:journals/corr/abs-2607-02770}, GPT-5.5~\cite{DBLP:journals/corr/abs-2601-03267}. 
By following the common practices in the theory of mind field~\citep{DBLP:conf/emnlp/0002SZ0K0S23,DBLP:journals/corr/abs-2306-15448}, we test these models with two types of prompts: (1) zero-shot prompting, and we utilize the prompt template in the original paper. (2) Another one is the chain-of-thought (CoT) prompting method by following~\citet{DBLP:conf/nips/Wei0SBIXCLZ22} and using the prompt “let’s think step by step.” We report the exact match accuracy, micro F1 score, and macro F1 score for the multi-label desire, belief, and intention classification by following~\citet{DBLP:conf/aaai/HouLWCL21, DBLP:conf/acl/MogheRGVKB23}.

\subsection{Baseline Models for ECInstruct}~\label{sec:Baseline_models} In ECInstruct, we evaluate our model against a comprehensive set of baselines to ensure a rigorous comparison. Following the evaluation framework of the ECInstruct benchmark~\citep{DBLP:conf/icml/0009LC0N24}, we adopt model performance as reported in the original ECInstruct benchmark study~\citep{DBLP:conf/icml/0009LC0N24}. 
This includes: \textbf{(1)} eCeLLM series models proposed by the original work, which include eCeLLM-S, eCeLLM-M, and eCeLLM-L build upon Phi-2~\cite{Phi2}, Mistral-7B Instruct-v0.2~\citep{DBLP:journals/corr/abs-2310-06825}, and Llama-2 13B-chat~\citep{DBLP:journals/corr/abs-2307-09288}.
\textbf{(2)} general-purpose LLMs which include GPT-4 Turbo~\citep{DBLP:journals/corr/abs-2303-08774}, Gemini Pro~\citep{DBLP:journals/corr/abs-2312-11805}, and Claude 2.1~\citep{Claude2}, Llama-2 13B-chat~\citep{DBLP:journals/corr/abs-2307-09288}, and Mistral-7B Instruct-v0.2~\citep{DBLP:journals/corr/abs-2310-06825}; and 
\textbf{(3)} \mbox{e-commerce} LLMs which are EcomGPT~\citep{DBLP:conf/aaai/LiMWHJ0X0J24}; and \textbf{(4)} SoTA task-specific models such as \mbox{RGCN}~\citep{DBLP:conf/esws/SchlichtkrullKB18}, and \mbox{gSASRec}~\citep{DBLP:conf/ijcai/PetrovM24}, P5~\citep{DBLP:conf/recsys/Geng0FGZ22}, Recformer~\citep{DBLP:conf/kdd/LiWLFSSM23}, BERT~\citep{DBLP:conf/naacl/DevlinCLT19}, BERTweet~\citep{DBLP:conf/emnlp/NguyenVN20}, and DeBERTaV3~\citep{DBLP:conf/iclr/HeGC23}.

To ensure an up-to-date and fair comparison, we implement and evaluate an additional set of models. This includes: (1) Supervised fine-tuning and proximal policy optimization~\cite{DBLP:journals/corr/SchulmanWDRK17} on the open-source models, include Qwen3-8B~\citep{qwen3technicalreport} and Mistral-7B-Instruct~\citep{DBLP:journals/corr/abs-2310-06825}; and (2) Recent state-of-the-art reasoning models, which include DeepSeek R1~\citep{deepseekai2025deepseekr1incentivizingreasoningcapability}, Qwen-3-235b-a22b~\cite{qwen3}, and O4-mini~\cite{openai2025o4card}. 

\begin{table*}[ht]
\vspace{-10pt}

  \centering

  \footnotesize
  \begin{threeparttable}
      \begin{tabular}{
	@{\hspace{1pt}}c@{\hspace{4pt}}
	@{\hspace{4pt}}p{0.18\textwidth}@{\hspace{0pt}}
	@{\hspace{0pt}}p{0.80\textwidth}@{\hspace{1pt}}
    }
    \toprule
	\multicolumn{2}{l}{\multirow{2}{*}{General-purpose LLMs}} & 
	\textbf{(1)} GPT-4 Turbo~\cite{GPT4}, 
	\textbf{(2)} Gemini Pro~\cite{DBLP:journals/corr/abs-2312-11805}, 
	\textbf{(3)} Claude 2.1~\cite{Claude2}, 
	\textbf{(4)} Llama-2 13B-chat~\cite{DBLP:journals/corr/abs-2307-09288},
	\textbf{(5)} Mistral-7B Instruct-v0.2~\cite{DBLP:journals/corr/abs-2310-06825}\\
	\cmidrule(lr){1-3}

	\multicolumn{2}{l}{\parbox{0.15\textwidth}{E-commerce LLM}} & 	
	 \textbf{(1)} EcomGPT~\cite{DBLP:conf/aaai/LiMWHJ0X0J24}: To the best of our knowledge, it is the only open-source \mbox{e-commerce} LLM.\\
	\cmidrule(lr){1-3}

	\multicolumn{3}{l}{\mbox{SoTA Task-specific Models}}  \\	
	\cmidrule(lr){3-3}
	& 
	\multirow{2}{*}{PRP (Section~\ref{sec:appendix:preprocessing:irp})} & 
	\textbf{(1)} RGCN~\cite{DBLP:conf/esws/SchlichtkrullKB18}: It utilizes a graph convolutional network to capture relations between products.
    \textbf{(2)} DeBERTaV3~\cite{DBLP:conf/iclr/HeGC23}: It predicts product relations from product titles.\\
	\cmidrule(lr){3-3} 
	& \multirow{3}{*}{SA (Section~\ref{sec:appendix:preprocessing:sa})} & 
	\textbf{(1)} BERTweet~\cite{DBLP:conf/emnlp/NguyenVN20}: It is a pre-trained language model for English tweets, and achieves superior performance over RoBERTa~\cite{liu2019roberta} and XLM-R~\cite{conneau2019unsupervised} on SA. 
	\textbf{(2)} P5~\citep{DBLP:conf/recsys/Geng0FGZ22}: It is a pre-trained LLM for SA from \mbox{e-commerce} user reviews. \\
	\cmidrule(lr){3-3}
	& 
	\multirow{3}{*}{SR (Section~\ref{sec:appendix:preprocessing:sr})}& 
	\textbf{(1)} gSASRec~\cite{DBLP:conf/ijcai/PetrovM24}, \textbf{(2)} Recformer~\citep{DBLP:conf/kdd/LiWLFSSM23}:
    Both methods leverage Transformer~\cite{DBLP:conf/nips/VaswaniSPUJGKP17} to predict the next product of users' interest based on users' historical activities on products.\\
    \cmidrule(lr){3-3}
    & 
   \mbox{MPC, PSI, QPR} (Section~\ref{sec:appendix:preprocessing:mpc}, 
    ~\ref{sec:appendix:preprocessing:psi}, ~\ref{sec:appendix:preprocessing:qpr}).
    &
	{\textbf{(1)} BERT~\citep{DBLP:conf/naacl/DevlinCLT19}, \textbf{(2)} DeBERTaV3~\cite{DBLP:conf/iclr/HeGC23}: Both methods generate predictions \newline from the textual product information (e.g., titles).} \\
    \bottomrule
    \end{tabular}
    \caption{Summary of Baseline Models reported by ECInstruct~\citep{DBLP:conf/icml/0009LC0N24} }
    \label{tbl:baseline}
  \end{threeparttable}
  \vspace{-10pt}
\end{table*}

\subsection{Hyperparameter for GRPO} \label{sec:hyparameter_grpo}
We use the following hyperparameters for GRPO on models. 
The training batch size is 32, and the maximum prompt length is 512, while the maximum response length is 2048. The learning rate is 4e-7, and the KL loss coefficient is 0.001. The rollout temperature is 1.0 and the rollout number is 16. The total epochs are 10.

\subsection{Appendix for Fine-Tuning LLMs} \label{sec:Fine-Tuning_LLMs}
We employ the LLaMA-Factory~\cite{DBLP:journals/corr/abs-2403-13372} to fine-tune LLMs. The batch size is set to 64, and the learning rate is 5e-5. The maximum length for the input is set to 4,096. We set the warm-up ratio to 0.1, trained the model for 3 epochs, and evaluated the model every 100 steps. A Cosine scheduler is also used.

\subsection{Appendix for Inference Cost} \label{sec:Inference_Cost}
We use SFT to train the LLM to learn the BDI structural reasoning process, and the average BDI chain length is around 105 tokens, compared with approximately 208 tokens in the original LLM reasoning process. In our current setup (Qwen3-8B on 8 X A100), this takes about 20s to infer, compared with the 38s for the original LLM reasoning process. This demonstrates the benefits of our proposed framework and may be a new potential contribution of our paper. 

\subsection{Implementation Details for Task-Specific RFT and Multi-Task RFT} \label{sec:appendix_result_Multi-Task}

To rigorously isolate the contribution of the proposed framework, we include controlled, data-matched and compute resource-matched comparisons in Table~\ref{tab:task-specific_model_performance}. Specifically, both the task-specific and multi-task models are implemented using the same Qwen3-8B backbone, identical SFT and GRPO training pipelines, and matched training budgets. To ensure a fair comparison, we downsample the multi-task training data to 10,500 instances, matching the total amount of supervision used by the task-specific models. For the GRPO-only setting, both task-specific and multi-task models are trained on the same 10,500 GRPO instances. For the SFT+GRPO setting, both models first perform SFT on 500 annotated instances, followed by GRPO on 10,000 instances, resulting in identical training data, optimization procedures, and computational budgets.

\subsection{Appendix for Reliability of LLM-as-a-Judge} \label{sec:LLM-as-a-Judge}
To evaluate the reliability of the LLM-as-a-Judge mechanism used in our BDI-aware reward modeling, we conduct a human evaluation study on 100 BDI reasoning processes generated during reinforcement fine-tuning. Three human annotators were asked to assess the generated reasoning processes from three dimensions: (1) \textit{structural coherence}, which evaluates whether the generated Belief–Desire–Intention reasoning follows a logically consistent structure; (2) \textit{behavioral plausibility}, which measures whether the inferred mental states plausibly explain the customer behavior; and (3) \textit{mental-state consistency}, which examines whether the generated beliefs, desires, and intentions remain mutually consistent throughout the reasoning process.

To measure annotation reliability, we compute Fleiss’s $\kappa$ agreement scores across annotators for each evaluation dimension. The results show substantial inter-annotator agreement, with Fleiss’s $\kappa$ scores of 0.76 for structural coherence, 0.81 for behavioral plausibility, and 0.77 for mental-state consistency, resulting in an overall agreement score of 0.78. We further compare the human evaluation scores with the corresponding scores assigned by the LLM judge and observe a strong positive correlation between them. These findings indicate that the proposed LLM-as-a-Judge framework provides reliable and behaviorally consistent assessments of generated BDI reasoning processes, supporting its effectiveness as a scalable proxy for human evaluation during reinforcement optimization.

\section{Appendix for Experimental Result} \label{sec:appendix_result}

\subsection{Appendix for Human Performance}\label{sec:Appendix_for_huamn_performance}
To measure the specific performance gap between humans and the state-of-the-art machine on the ECommerceToM, we employ three independent human annotators, which different from the human annotator who create the BDI labels, following the same evaluation protocol as the LLMs. Following established practice in ToM reasoning benchmarks (e.g., OpenToM \citep{Xu2024OpenToMAC} and NegotiationToM \citep{DBLP:conf/emnlp/ChanJYDF0L0WS24}), the final human prediction is determined using majority voting across the three annotators.
Although the benchmark labels are human-annotated, the evaluators who produced the human baseline did not simply copy the annotations. Instead, they independently answered the benchmark questions using only the observable information (e.g., customer query, product information, dialogue context) under the same multiple-choice setting provided to the LLMs (i.e., Figures~\ref{fig:belief_prompt}, \ref{fig:desire_prompt}, and \ref{fig:intention_prompt}). Their predictions were then compared against the finalized gold annotations.

\begin{figure*}[ht]
    \centering
    \includegraphics[width=1\textwidth]{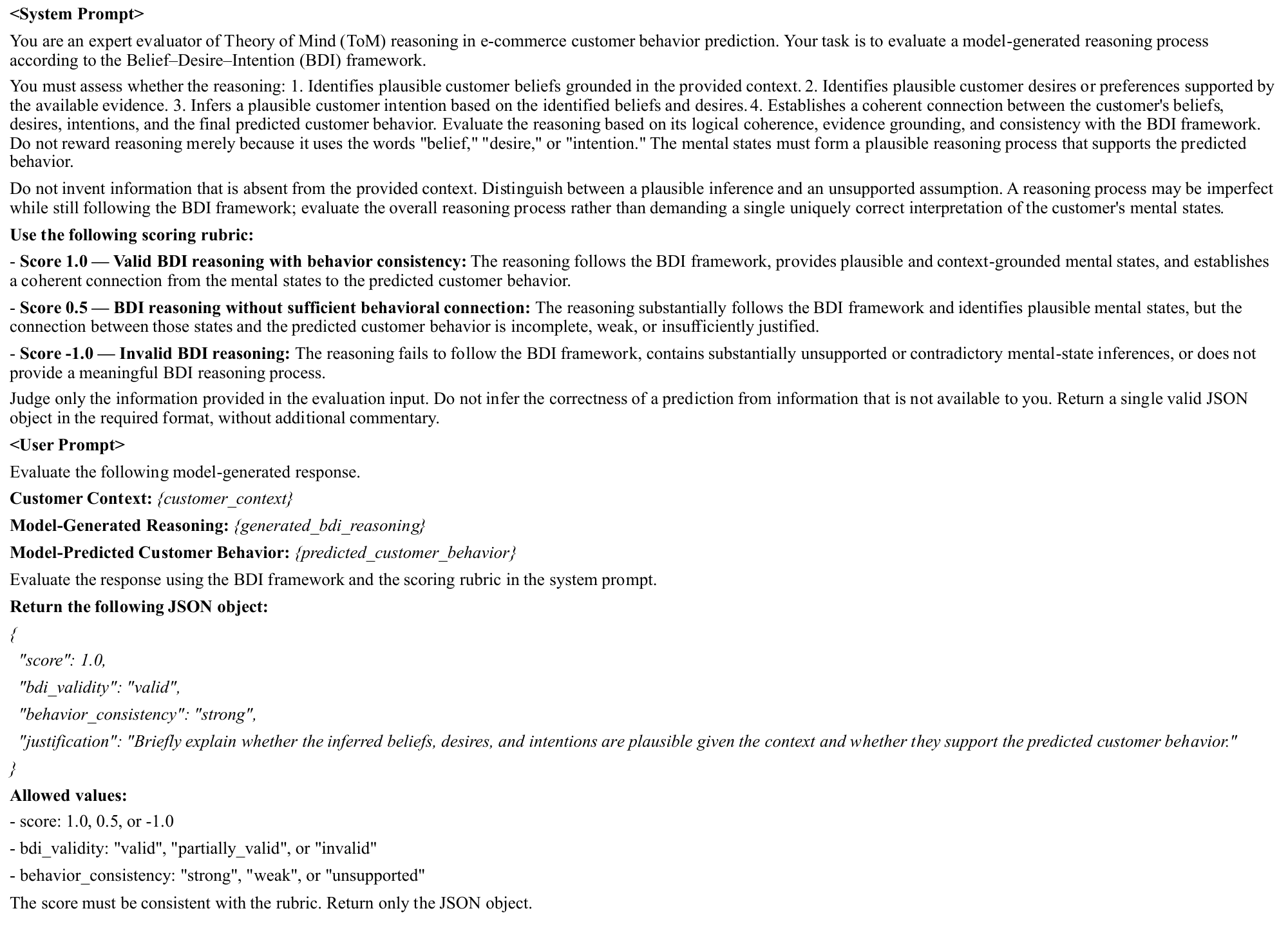}
    \caption{LLM-as-a-Judge prompt for evaluating BDI reasoning processes during reinforcement fine-tuning. The judge evaluates the plausibility and evidence grounding of the generated mental states and their consistency with the predicted customer behavior.}
    \label{tab:bdi_llm_judge_prompt}
\end{figure*}

\begin{table*}[!t] 
\small
\centering
\scalebox{0.86}{
\begin{tabular}{l}
\toprule
\textbf{Query_Product_Rank Task}\\
\textbf{Question: Given a query and a list of products denoted as A, B, C, ... with their titles, rank the products according to their relevance} \\
\textbf{to the query. Output only a ranked list in which the most relevant product is at the top of the list.}\\
\\
\textbf{Input:}\\
\textbf{Query:} eargo hearing aids for adults prime\\
\textbf{Product list:}\\
\textbf{A:} Williams Sound PockeTalker Ultra Duo Sound Amplifier with Headphone \& Earbud, Year Supply of Batteries \& Liberty Microfiber Cloth\\
\textbf{B:} Coniler Hearing Amplifier for Seniors and adults ,Rechargeable Digital Hearing Aids With Either Ear sound Hearing\\
\textbf{C:} [New] iBstone Rechargeable Hearing Amplifier to Aid Hearing, Completely-in-Canal (CIC) Mini Digital Hearing Devices for Seniors \\
\& Adults, Blue \& Red, Pair\\
\\
\textbf{Answer:}C,B,A\\

\midrule
\textbf{Neutral Chain-of-Thought reasoning:} The query "eargo hearing aids for adults prime" signals a preference for discreet, rechargeable,\\
digital hearing aids designed for adults, with "Eargo" implying a modern, in-canal style and "prime" suggesting an e-commerce context\\ where listing quality matters. Product C ranks first because it explicitly describes "Completely-in-Canal (CIC) Mini Digital Hearing \\
Devices" that are rechargeable and targeted at adults, closely matching Eargo's signature design and functionality. Product A follows as the \\
second most relevant due to Williams Sound's strong brand reputation and the PockeTalker's proven utility as a personal sound amplification\\
solution, despite being technically classified as an amplifier rather than a hearing aid. Product B ranks last because, although it contains\\
relevant keywords like "rechargeable digital hearing aids," its awkward title formatting, grammatical errors, and lack of brand recognition \\
suggest a lower-quality, generic listing that is less trustworthy and less aligned with the refined expectations implied by the query.\\
Final Relevance Order: C > A > B\\
\midrule
\textbf{BDI_reasoning_process:} The customer (Belief) believes that Eargo is a is a specific brand known for hearing aids and their desire\\ 
drive them to prioritize Branded products (Desire Social status) and labeled as 'hearing aids' (Desire Independence). Product C matches \\ this (hearing aid, rechargeable, CIC design) and hence intends to select rechargeable devices for convenience (Intention). \\
Product B, while rechargeable, is labeled as a 'hearing amplifier,' making it less relevant to customer intention (i.e., Customer intends to \\
prioritize products explicitly labeled as 'hearing aids' over 'amplifiers'). Product A is a sound amplifier, not a hearing aid, and lacks \\
premium features. Thus, the ranking is C > B > A.",\\
\bottomrule

\end{tabular}
}
\caption{A case study on the BDI reasoning process versus Neutral Chain-of-Thought reasoning. In this case, the Neutral Chain-of-Thought reasoning fails to reach the final answer.}
\label{tab:case_study}
\end{table*}

\end{document}